\documentclass[11pt]{article}

\usepackage{amsmath,amssymb,amsthm}
\usepackage{graphicx}
\usepackage{booktabs}
\usepackage{multirow}
\usepackage{subcaption}
\usepackage{natbib}
\usepackage{algorithm}
\usepackage{algpseudocode}
\usepackage{geometry}
\usepackage{xcolor}
\usepackage{hyperref}
\hypersetup{
  colorlinks=true,
  linkcolor=blue,
  citecolor=blue,
  urlcolor=blue
}
\usepackage{dsfont}
\usepackage{mathtools}
\usepackage{float}
\usepackage[symbol]{footmisc}

\newtheorem{assumption}{Assumption}

\newtheorem{theorem}{Theorem}
\newtheorem{lemma}{Lemma}

\newcommand{\Input}{\Require}

\title{Derivative-relaxed Generalized Linear Bandits}
\date{}

\begin{document}

\begin{center}
    {\Huge Derivative-relaxed Generalized Linear Bandits} \\[1.5em]
    {\large Tianshuo Zheng\textsuperscript{1}, Ting Wu\textsuperscript{1},  Zhi-Hua Zhou\textsuperscript{2} and Keqin Liu\footnote{Corresponding author: keqin.liu@xjtlu.edu.cn}\textsuperscript{3}} \\[1em]
    \textsuperscript{1}School of Mathematics, Nanjing University, Nanjing, 210093, China \\
  \textsuperscript{2} School of Artificial Intelligence, Nanjing University, National Key Laboratory for Novel Software Technology, Nanjing, 210023, China \\
  \textsuperscript{3} School of Mathematics and Physics, Xi'an Jiaotong-Liverpool University, Suzhou, 215123, China
\end{center}

\begin{abstract}
Generalized linear bandits (GLB) involve sequential decision-making with nonlinear reward responses. We study this problem under heavy-tailed reward noise, assuming only a bounded $(1+\varepsilon)$-th moment for some $\varepsilon\in(0,1]$. A common assumption in existing GLB analysis is that the link derivative has a known lower bound $\kappa>0$, which rules out responses that seem locally flat. Building on the extended Huber method, we propose a derivative-relaxed variant DR-EHM that calibrates its adaptive scaling through finite-difference increments rather than point-wise derivative bounds. We also eliminate the link's differentiability and present another definition of $\kappa$. When $\kappa$ exists, DR-EHM attains a near-optimal regret bound of order $\widetilde{\mathcal{O}}(d^{3/2}T^{1/(1+\varepsilon)})$; even when the derivative vanishes, it retains sublinear regret of order $\widetilde{\mathcal{O}}(d^{3/2}T^{1-\varepsilon/[C(1+\varepsilon)]})$ for some exponent $C>1$. Here $d$ is the feature dimension and $T$ is the time horizon. The algorithm preserves one-pass updates, and its total time complexity is $\mathcal{O}(d)$ per round, independent of $T$. Numerical results are consistent with our theoretical analyses.
\end{abstract}

\section{Introduction}
Bandit learning studies sequential decision problems in which a player repeatedly selects an action, observes the feedback associated with that action, and uses the accumulated information to guide subsequent decisions. Its defining feature is partial feedback: the learner observes the reward of the selected action, but generally does not know the reward expectation. The resulting exploration--exploitation trade-off was first formalized in stochastic multi-armed bandits (MAB), where each arm is described by an unknown reward distribution~\cite{robbins1952some}. Contextual bandits enrich this model by revealing side information before each decision, and stochastic linear bandits (SLB) impose a shared low-dimensional parameterization on the mean reward. These developments made it possible to generalize across actions rather than estimate each arm independently, and helped establish bandit learning as a foundation for recommendation, online advertising, and adaptive resource allocation~\cite{li2010contextual,chu2011contextual,abbasiyadkori2011improved}.

Generalized linear bandits (GLB) extend the linear reward model by applying a known link function to the linear predictor. In particular, the mean reward takes the form $\mu(x^\top\theta_*)$, where $x$ is the selected action vector, $\theta_*$ is an unknown feature, and $\mu$ is a prescribed nonlinear function. For instance, logistic links are natural for binary feedback. The GLB formulation thus preserves a finite-dimensional index while allowing the reward to vary nonlinearly. Early work developed reward-space optimism for parametric nonlinear bandits, and later work established sharper finite-sample confidence bounds and regret guarantees for generalized linear contextual bandits~\cite{filippi2010parametric,li2017provably}. Online stochastic gradient and one-pass methods subsequently addressed the computational burden of repeatedly solving maximum-likelihood problems, showing that efficient updates are possible without discarding the GLB structure~\cite{ding2021efficient,zhang2025onepass}.

A further challenge arises when received reward noise is heavy-tailed. In contrast to sub-Gaussian distributions, a heavy-tailed distribution may have no finite variance, in which case rare but large observations can dominate ordinary least-squares estimates and invalidate standard concentration arguments. Robust estimators based on truncation, median-of-means, and Catoni- or Huber-type constructions appear more compatible with weaker moment assumptions. In heavy-tailed MAB, this line of work established optimal regret bounds $\mathcal{O}(\log T)$ that depend explicitly on the moment order; whereas in linear bandits, after establishing the lower bound of regret $\Omega(T^{1/(1+\varepsilon)})$, the near optimal regrets up to logarithmic factors were achieved~\cite{bubeck2013bandits,shao2018almost}.

The heavy-tailed distribution has also been studied directly for GLB. \cite{xue2023efficient} developed efficient truncation-based and mean-of-medians algorithms for the generalized linear model, attaining nearly optimal regret under a finite $(1+\varepsilon)$-th moment condition. More recent work has combined robust regression with variance adaptation and corruption tolerance in generalized linear reward models~\cite{yu2025corruption}. These results nevertheless leave open to the effectiveness of weaker link regularity and the computational cost of maintaining robust estimates online. In particular, a regret guarantee under heavy-tailed feedback that permits the link to become locally flat remains open.

A parallel line of bandit research focuses on computationally efficient algorithms. For example, online mirror descent (OMD) in online learning updates the parameter estimate using the current reward while not revisiting historical data. Based on this, \cite{wang2025heavy} developed a one-pass Huber regression method for heavy-tailed linear bandits. Recent works in GLB have also established nearly optimal regret together with $\mathcal{O}(1)$ complexity per step by some efficient estimator with robustness, such as stochastic gradient descent (SGD), online truncation and OMD~\cite{ding2021efficient,xue2023efficient,zheng2026nonlinearbandit}.

The derivative condition is an important part of link regularity in generalized linear model. A uniform lower bound $\mu'(z)\geq\kappa>0$ ensures that the link increases throughout the feasible domain at a stable pace. Although convenient for confidence set and regret analyses, it excludes non-differentiable link functions and those whose derivative reaches zero at some point in the feasible domain. Consequently, the question we address is whether a heavy-tailed GLB algorithm can retain a high-probability confidence guarantee and sublinear regret by relaxing current derivative condition requirement to extend its expressive ability. 

We introduce the derivative-relaxed extended Huber method (DR-EHM) to solve the above problem. When $\mu'$ exists on $[-S,S]$, we retain $\kappa$'s definition as the lower bound of $\mu'$. Instead, when the link is not differentiable, $\kappa$ is defined as
\begin{align}\label{kappa_def}
    |\mu(x)-\mu(y)| \geq \kappa|x-y|, \quad \forall x,y \in[-S,S].
\end{align}
One can verify that once link's differentiability is recovered, $\kappa$ indeed refers to  the lower bound of $\mu'$. The algorithm keeps the classic action selection rule and one-pass OMD structure of GLB-EHM~\cite{zheng2026nonlinearbandit}, but replaces derivative-based scaling with a finite-scale increment of the link function. At each round, the method evaluates valid forward or backward secants around the current linear predictor: at the boundary, it utilizes the direction that remains inside the domain. This structure removes link differentiability and further eliminates the existence of $\kappa$. 

\subsection{Our Contributions}
Our contributions are summarized as follows:
\begin{itemize}
    \item We develop DR-EHM for generalized linear bandits with heavy-tailed rewards. The method uses finite-difference increments to define its adaptive scaling parameters while preserving one-pass updates. We also remove the requirement that the link function be differentiable, which broadens the applicability of the GLB framework.
    \item We establish a high-probability confidence region guarantee and upper regret bounds under two distinct regimes. Particularly, under circumstance when $\kappa$ in~\eqref{kappa_def} exists, our regret $\widetilde{\mathcal{O}}(d^{3/2}T^{1/(1+\varepsilon)})$ achieves the optimal time exponent, up to logarithmic and dimension-dependent factors~\cite{shao2018almost}.
    \item We introduce a polynomial secant regime with exponent $C>1$, under which the link derivative is allowed to vanish if differentiability is permitted. The quadratic link provides a concrete example of this situation and illustrates a larger sublinear regret.
\end{itemize}

\paragraph{Positioning of Our Work.}
Recent single-index bandit studies generalized linear reward structures even when the link function is unknown, and develops methods that avoid specifying its functional form~\cite{kang2026singleindex}. This form of relaxation differs from ours: DR-EHM assumes a known link function but only a $(1+\varepsilon)$-th finite moment noise and relaxes the condition on link derivative. While in \cite{kang2026singleindex}, they assume finite variance noise, as well as action drawn from a certain distribution $\mathcal{F}$ and additional condition on the known probability dense function $p(\cdot)$ with respect to $\mathcal{F}$.

Nevertheless, it is necessary to distinguish the two types of relaxation considered in our work. The first concerns how the algorithm accesses the link function: DR-EHM uses function values at nearby points of $X_t^T\theta_t$ in each round $t$ and does not require knowledge of derivatives. The second concerns the assumptions needed for a regret guarantee. Table~\ref{tab:comparison_lb_glb} provides a comparison between recent algorithms arising in SLB and GLB problems.

\subsection{Related Work}
\label{subsec:related-work}
We review the bandit and online-learning literature most closely related to our setting.
\paragraph{Contextual Bandits.}
The bandit literature has developed from stochastic MAB, in which each action is associated with an unknown but fixed reward distribution. In contextual bandits, by contrast, the reward of each action depends on a hidden context, which the learner must infer from the revealed side information. Contextual linear bandit algorithms such as OFUL exploit a finite-dimensional parameterization and confidence ellipsoids to balance exploration and exploitation. Generalized linear model extends this framework by passing the linear predictor through a nonlinear link. Early work developed parametric confidence-based algorithms for this model, while later analyses sharpened the finite-sample estimation and regret guarantees under different assumptions on the type of noise and link function~\cite{abbasiyadkori2011improved,li2010contextual,chu2011contextual,filippi2010parametric,li2017provably,ding2021efficient,xue2023efficient}. In these methods, quantitative control of the link function — often through a positive lower bound on its derivative — is crucial for converting estimation error.
\paragraph{Heavy-tailed Noise.}
The sub-Gaussian noise assumption commonly used in stochastic bandits can be restrictive when observations contain extreme outcomes with much higher frequency. As heavy-tailed noise arises in scenarios like financial markets and wireless communication, researchers start to measure intense errors by some weaker conditions. A widely studied alternative is to assume a finite $(1+\varepsilon)$-th moment, with $\varepsilon\in(0,1]$. The parameter $\varepsilon$ measures how much tail information is available: $\varepsilon=1$ reduces to a finite variance. Early in MAB research, \cite{liu2011mab} first proposed deterministic sequencing of exploration and exploitation (DSEE) to handle heavy-tailed interference and achieved $\mathcal{O}(T^{1/(1+\varepsilon)})$ regret. \cite{vakili2013dsee} subsequently refined DSEE with an adjustable parameter and attained the logarithmic regret under some strong assumptions on arm parameters and player's knowledge. \cite{chen2022frequentist} later extended adaptive DSEE to complex dynamic models. \cite{bubeck2013bandits} also developed robust UCB estimators and a basic framework for regret analysis under such moment conditions. They established worst case bound $\mathcal{O}(T^{1/(1+\varepsilon)})$ and achieved instance-dependent upper bound $\mathcal{O}(\log T)$. The follow-up algorithm ERUCB requires minimal prior information and restrictions on the arm parameters to attain logarithmic regret~\cite{liu2026extended}. 

The same issue becomes pronounced in SLB, where \cite{shao2018almost} studied this setting and first obtained regret lower bound $\Omega(T^{1/(1+\varepsilon)})$ with nearly matching upper bound $\widetilde{\mathcal{O}}(T^{1/(1+\varepsilon)})$. The heavy-tailed GLB literature has also developed estimators that are based on a variety of losses and regressions. \cite{xue2023efficient} proposed CRTM and CRMM based on truncation means and median-of-means to achieve $\widetilde{\mathcal{O}}(T^{1/(1+\varepsilon)})$. Taking advantage of minimum-distance estimator(MDE), \cite{tajdini2026improvedregretboundslinear} improved dimension dependence on regret by $\widetilde{\mathcal{O}}(d^{(1+3\varepsilon)/[2(1+\varepsilon)]}T^{1/(1+\varepsilon)})$. \cite{yu2025corruption} considered a more complex model that combines heavy-tailed rewards with adversarial corruption and developed variance-aware adaptive Huber regression. 

Computational efficiency in GLB has also been widely investigated. \cite{ding2021efficient} used online stochastic gradient updates together with Thompson sampling, avoiding repeated maximum-likelihood optimization. \cite{zhang2025onepass} later developed a one-pass OMD-based GLB method and obtained nearly optimal regret. Moreover, \cite{pmlr-v337-tani26a} investigated the contextual linear bandits problem under the simultaneous presence of adversarial corruption and a finite $(1+\varepsilon)$-th moment noise. It proposed computationally efficient algorithm based and established an additive regret bound that unifies  previous results under the finite-variance assumption. These works are significant complements to DR-EHM in time complexity. 
\paragraph{Online Learning and Zeroth-order Optimization.}
Online convex optimization (OCO) provides a general framework for sequential decision-making. In each round, a learner chooses a point in the feasible domain and receives a loss function or gradient information. Online gradient descent and online mirror descent provide canonical update rules and regret analyses for this setting; the latter accommodates non-Euclidean geometries through a suitable regularizer~\cite{zinkevich2003online}. Under heavy-tailed feedback, however, raw stochastic gradients may fluctuate substantially, motivating adaptive learning rates and robust strategies. \cite{zhang2022parameterfree} studied high-probability parameter-free regret guarantees for online convex optimization with heavy-tailed stochastic subgradients. \cite{liu2026oco} further analyzed classical online optimization methods under bounded-moment stochastic gradients.

Zeroth-order (ZO) optimization minimizes an objective function using only function value queries, entirely avoiding gradient computations. The classic approach estimates gradients by probing the function along random perturbation directions, a principle pioneered by~\cite{spall1992multivariate}. While early methods suffered from poor dimension dependence, recent theoretical advances have significantly tightened their sample complexity bounds, narrowing the gap with first-order methods. ZO optimization is now widely used for memory-efficient fine-tuning of large language models, enabling model training at inference and memory costs of the same level without backpropagation~\cite{malladi2023mez}. To some extent, these attempts gave us much inspiration.
\begin{table*}[!t]
\centering
\caption{Representative linear and generalized linear bandit works.}
\label{tab:comparison_lb_glb}
\scriptsize
\setlength{\tabcolsep}{2.6pt}
\renewcommand{\arraystretch}{1.5}
\begin{tabular*}{\textwidth}{@{\extracolsep{\fill}}p{2.5cm}p{1.0cm}p{4.4cm}p{5.5cm}p{2.7cm}@{}}
\toprule
\textbf{Method} & \textbf{Model} &\textbf{Noise} & \textbf{Link Function Condition}  & \textbf{Regret order} \\
\midrule
OFUL~\cite{abbasiyadkori2011improved}
& SLB
& sub-Gaussian
& -
& $\widetilde{\mathcal O}(d\sqrt{T})$ \\
GLM-MLE~\cite{li2017provably}
& GLB
& sub-Gaussian
& twice differentiable; $\kappa$ exists and known; second-order derivative upper bound $M_\mu$
& $\widetilde{\mathcal O}(\sqrt{dT})$ \\
CRTM/CRMM~\cite{xue2023efficient}
& GLB
& bounded $(1+\varepsilon)$-th moment $\nu$
& differentiable; $\kappa$ exists and known
& $\widetilde{\mathcal O}(dT^{1/(1+\epsilon)})$ \\
RS-GLinCB \cite{sawarni2024generalized}
& GLB
& reward $r\in[0,R]$ a.s.
& twice differentiable; $\kappa$ exists and unknown; a known control efficient $R$
& $\widetilde{\mathcal O}(d\sqrt{T})$\\
Huber-OMD~\cite{wang2025heavy}
& SLB 
& bounded $(1+\varepsilon)$-th moment $\nu$
& -
& $\widetilde{\mathcal O}(dT^{1/(1+\epsilon)})$ \\
One-pass GLB~\cite{zhang2025onepass}
& GLB
& sub-Gaussian
& twice differentiable; $\kappa$ exists and unknown; a known control efficient $R$
& $\widetilde{\mathcal O}(d\sqrt{T})$ \\
GLB-EHM~\cite{zheng2026nonlinearbandit}
& GLB
& bounded $(1+\varepsilon)$-th moment $\nu_t$
& twice differentiable; $\kappa$ exists and unknown; a known control efficient $K$
& $\widetilde{\mathcal O}(dT^{1/(1+\epsilon)})$ \\
\textbf{DR-EHM (ours)}
& GLB
& bounded $(1+\varepsilon)$-th moment $\nu_t$
& not differentiable; $\kappa$ exists and unknown \quad
$\kappa$ does not exist; a known exponential $C$
& $\widetilde{\mathcal O}(d^{3/2}T^{1/(1+\epsilon)})$
$\widetilde{\mathcal O}(d^{3/2}T^{1-\varepsilon/C(1+\epsilon)})$\\
\bottomrule
\end{tabular*}
\vspace{1mm}
\begin{minipage}{\textwidth}
\scriptsize
\end{minipage}
\end{table*}

\section{Preliminaries}\label{section_preliminaries}
This section gives a brief introduction to the heavy-tailed GLB model and its basic assumptions. For $x\in\mathbb R^d$, we write $\|x\|_p$ for its $p$-norm. For a positive semi-definite matrix $M\in\mathbb R^{d\times d}$, we define $\|x\|_M=(x^\top Mx)^{1/2}$. Let $B_d=\{x\in\mathbb R^d:\|x\|_2\leq1\}$ denote the closed Euclidean unit ball. We also let $\langle\cdot,\cdot\rangle$ denote the standard inner product.

\subsection{GLB with Heavy-Tailed Reward}
\label{subsec:glb-model}
We consider a sequential decision problem over a horizon of $T$ rounds. Let $\{\mathcal F_t\}_{t\geq0}$ be the filtration generated by the observations and selected actions, with the predictable $\sigma$-field at round $t$ given by
\[
\mathcal F_{t-1}=\sigma(X_1,r_1,\ldots,X_{t-1},r_{t-1},X_t).
\]
At round $t\in[T]=\{1,2,\ldots,T\}$, the learner selects an action $X_t$ from a possibly time-varying feasible set $\mathcal X_t$ and observes a reward
\begin{equation}
    r_t=\mu(\langle X_t,\theta_*\rangle)+\varepsilon_t
    \label{eq:reward-model-original}
\end{equation}
where the unknown parameter $\theta_*$ belongs to some $\Theta\subset\mathbb R^d$. The noise satisfies the following condition: for some $\epsilon\in(0,1]$ and a predictable moment scale $\nu_t$,
\begin{equation}
\mathbb E[\varepsilon_t\mid\mathcal F_{t-1}]=0,
\quad
\mathbb E[|\varepsilon_t|^{1+\epsilon}\mid\mathcal F_{t-1}]
\leq \nu_t^{1+\epsilon}.
\label{eq:heavy-tail-moment}
\end{equation}
Unlike the sub-Gaussian assumption, this condition allows even infinite variance when $\varepsilon<1$ and therefore calls for more robust estimation.

The player seeks to maximize the cumulative expected reward. Equivalently, we aim to minimize the cumulative pseudo-regret, which is
\begin{equation}
    \mathcal R(T)=\sum_{t=1}^T
    \left[\mu(\langle X_t^*,\theta_*\rangle)
    -\mu(\langle X_t,\theta_*\rangle)\right],
    \label{eq:pseudo-regret}
\end{equation}
where $X_t^*\in\arg\max_{X\in\mathcal X_t}
\mu(\langle X,\theta_*\rangle)$ refers to any optimal arm at round $t$. 

We go on to impose the following standard boundedness and monotone link assumptions.
\begin{assumption}[Boundedness]
\label{assumption_bd}
For every $t\in[T]$, the feasible set satisfies $\mathcal X_t\subseteq B_d$, and the feature domain is
$\Theta=\{\theta\in\mathbb R^d:\|\theta\|_2\leq S\}$
where $S>0$ is known.
\end{assumption}
\begin{assumption}[Monotone Link]
\label{assumption_linkfunc}
The known link function $\mu$ is monotone increasing on $[-S,S]$.
\end{assumption}
\paragraph{Remark.}
Assumption~\ref{assumption_bd} ensures that $\langle X,\theta\rangle\in[-S,S]$ for every feasible action $X$ and every $\theta\in\Theta$. The monotonicity assumption ensures the equivalence between maximizing the linear predictor $\langle X,\theta_*\rangle$ and maximizing the real reward. The regret analysis imposes additional secant conditions with respect to the link function, which will be introduced in the next section.

\section{Derivative-relaxed Approach in GLB}
In this section, we introduce our algorithm based on Huber loss~\cite{huber1964robust} in heavy-tailed setting, namely Derivative-relaxed Extended Huber Method (DR-EHM), as shown in Algorithm~\ref{alg:DR-EHM}. For any $\tau>0$, define Huber loss
\begin{align}
    h_\tau(x)= 
\begin{cases} 
\frac{x^2}{2} & \text{if } |x| \le \tau, \\
\tau|x| - \frac{\tau^2}{2} & \text{if } |x| > \tau.
\end{cases}
\end{align}
Define the clipping function
\begin{align}
    f_\tau(x)=\max\{-\tau,\min\{x,\tau\}\}.
\end{align}
It is easy to see $f_\tau \in [-\tau,\tau]$, indicating that $f_\tau$ is bounded. The derivative of Huber loss can be directly computed as
\[
h'_\tau(x)=f_\tau(x).
\]
Given $\sigma_t>0$ and $\tau_t>0$, the gradient of the extended Huber loss $\nabla\ell_t(\theta)$, which was introduced in \cite{zheng2026nonlinearbandit}, can be written as
\begin{align}\label{grad_extendedhuberloss}
\nabla\ell_t(\theta)
=
-f_{\tau_t}\left(
z_t(\theta)
\right)\frac{X_t}{\sigma_t},
\end{align}
where $z_t(\theta)=\frac{r_t-\mu(X_t^\top\theta)}{\sigma_t}$. It bears great similarity to the original Huber loss gradient: its value is truncated outside the central region where $|z_t(\theta)| \leq \tau_t$.

\begin{algorithm}[!t]
\caption{Derivative-relaxed EHM (DR-EHM)}
\label{alg:DR-EHM}
\begin{algorithmic}[1]
\Input time horizon $T$, moment order $\varepsilon$, feature bound $S$, parameters $\delta,\lambda,\sigma_t,\sigma_{\min},\alpha, \tau_0$ (chosen later)
\State set $k=d\log(1+\frac{T}{\alpha_0\lambda\sigma_{\min}^2 d}),V_1 = \lambda I_d, \alpha_0=1, \Delta_\mu=\mu(S)-\mu(-S), {\theta}_1 = \mathbf{0}$ and $\beta_1=\sqrt{\lambda}S$
\For{$t = 1, 2, \ldots, T$}
    \State select $X_t = \arg\max_{x \in \mathcal{X}_t} \left\{ \langle x, {\theta}_t \rangle + \beta_{t} \|X\|_{V_{t}^{-1}} \right\}$
    \State receive reward $r_t$ and $\nu_t$
    \State set $\delta_t=\frac{\min\{2S,\beta_t\|X_t\|_{V_{t}^{-1}}\}}{2\sqrt{k}}$
    \State set $\gamma_t=\min_{\text{sgn}=\pm1}\left|\frac{\mu(X_t^T\theta_t +\text{sgn}\frac{\delta_t}{2})-\mu(X_t^T\theta_t)}{\mathbf{1}_{\{\text{sgn}\cdot X_t^T\theta_t \leq S-\frac{\delta_t}{2}\}}}\right|$
    \State set $\alpha_t=\max\left\{t^\alpha ,\mathbf{1}_{\{X_t\neq \mathbf{0}\}}\frac{\min\{2S,\beta_t\|X_t\|_{V_{t}^{-1}}\}}{\gamma_t} \right\} $ 
    \State set $\sigma_t$ as in Theorem~\ref{thm:confidence_region_bound}
    \State set $\tau_t=\tau_0 \frac{\sqrt{1+w_t^2}}{w_t} t^{\frac{1-\varepsilon}{2(1+\varepsilon)}}$ with $w_t=\frac{1}{\sqrt{\alpha_t}} \left\| \frac{X_t}{\sigma_t} \right\|_{V_{t}^{-1}}$
    \State update $V_{t+1} = V_{t} + \alpha_t^{-1} \sigma_t^{-2} X_t X_t^\top$
    \State calculate ${\theta}_{t+1}$ and $\beta_{t+1}$ by~\eqref{OMD update} and~\eqref{confidence region}
\EndFor
\end{algorithmic}
\end{algorithm}

 In Algorithm~\ref{alg:DR-EHM}, $\beta_t$ refers to the confidence region constructed in each round $t$ to measure the difference between $\theta_t$ and $\theta_*$. The update rules for $\theta_{t+1}$ and $\beta_{t+1}$ are given by
\begin{align}
\theta_{t+1} &=\arg\min_{\theta \in \Theta} \left\{ \langle \theta, \nabla\ell_{t}(\theta_t)\rangle + \frac{1}{2}\|\theta-\theta_t\|_{V_{t+1}}^2 \right\},\label{OMD update} \\
\beta_{t+1} &= \max_{1 \leq s \leq t}(\sqrt{\alpha_s})\Bigg( 38\sqrt{2}\tau_0t^{\frac{1-\varepsilon}{2(1+\varepsilon)}} \left( \sqrt{\log \tfrac{2T^2}{\delta}}+\frac{1}{19}\right)^2 + 2\sqrt{2k} \Bigg) + \sqrt{2\lambda} S.\label{confidence region}
\end{align}
With the aid of projection decomposition and the Sherman-Morrison formula, online mirror descent step~\eqref{OMD update} can be realized within time cost complexity $\mathcal{O}(d^3)$~\cite{wang2025heavy}. Our algorithm also performs a one-pass update, meaning that it only requires to store previous round's data. As a result, our algorithm shows purely $\mathcal{O}(d^3)$ computational cost per round, independent of $T$, which makes it convenient to realize and be applied to multiple scenarios.

Next, we demonstrate that $\beta_t$ acts as high probability upper bound to control the error between $\theta_t$ and $\theta_*$.
\begin{theorem}\label{thm:confidence_region_bound}
If we set
\begin{align*}
&\sigma_t =\max\left\{\nu_t,\sigma_{\min},\frac{1}{\sqrt{\alpha_t}}\left\|X_t\right\|_{V_{t}^{-1}},\sqrt{\frac{2\Delta_\mu\left\|X_t\right\|_{V_{t}^{-1}}}{\sqrt{\alpha_t}\tau_0t^{\frac{1-\varepsilon}{2(1+\varepsilon)}}}}\right\}, \sigma_{\min} = \Delta_\mu, 
\end{align*}
 then for any $\delta \in (0,1)$ and any $t \geq 1$, with probability at least $1-3\delta$, we have
\begin{align*}
\left\|\theta_{t}-\theta_{*}\right\|_{V_{t}} \leq 
\beta_{t}.
\end{align*}
\end{theorem}
Recalling the expression of $\beta_{t}$, we directly have $\beta_{t+1} = \widetilde{\mathcal{O}}\left(\max_{1 \leq s \leq t}(\sqrt{\alpha_s}) t^{\frac{1-\varepsilon}{2(1+\varepsilon)}}\right)$. Hence we should introduce extra assumptions to analyze the order of $\max_{1 \leq s \leq t}(\sqrt{\alpha_s})$. We will separately give two regret bounds and clarify assumptions they require to hold.

\subsection{Derivative Not Vanish}
\begin{assumption}\label{assum:regret_bound_1}
There exist some $L,\kappa>0$, such that for any $x,y \in [-S,S]$, it satisfies that $\kappa|x-y| \leq |\mu(x)-\mu(y)| \leq L|x-y|$.
\end{assumption}
Here $\kappa$ represents the lower bound on $\mu'$ if exists, or the minimum rate of change of $\mu$ if $\mu'$ doesn't exist. Under differentiability of $\mu$, this assumption appears as a common condition for effectiveness of both the algorithm and theoretical analysis in GLB problems~\cite{xue2023efficient,sawarni2024generalized,wang2025heavy}.
\begin{theorem}\label{thm:regret_bound_1}
Set $\sigma_t$, $\sigma_{\min}$ as in Theorem~\ref{thm:confidence_region_bound} and
\begin{align*}
\alpha = 0,~\lambda = d^{\frac{3}{2}},~\delta=\frac{1}{3T},~\tau_0 = \frac{\sqrt{2k}(\log3T)^{\frac{1-\varepsilon}{2(1+\varepsilon)}}}{(\log\frac{2T^2}{\delta})^{\frac{1}{1+\varepsilon}}}.
\end{align*}
Suppose that $\nu_t \leq \nu$. Then, under Assumption~\ref{assumption_bd},~\ref{assumption_linkfunc} and~\ref{assum:regret_bound_1}, with probability at least $1-\frac{1}{T}$, we obtain 
\[
\mathcal{R}(T)  
\leq \widetilde{\mathcal{O}}\left( \max\{ \nu,2LS \} \frac{d^{\frac{3}{2}}L}{\kappa}T^{\frac{1}{1+\varepsilon}}\right),
\]
where $\widetilde{\mathcal{O}}(\cdot)$ indicates that logarithmic factors with respect to $T$ have been hidden. 
\end{theorem}  
The regret order is $T^{\frac{1}{1+\varepsilon}}$ ,which is almost optimal according to the lower bound $\Omega(T^{\frac{1}{1+\varepsilon}})$ in \cite{shao2018almost}. Many usual functions fit Assumption~\ref{assum:regret_bound_1}, such as linear, logit and exponential. Finite difference increments in our algorithm act much milder than derivative bounds, which merely need function values to take effect. Regret leading factor $d^{3/2}$ is slightly larger than $d$ \cite{xue2023efficient,yu2025corruption,zheng2026nonlinearbandit}, which can be interpreted as additional estimation cost for $\kappa$.

\subsection{Vanishing Derivatives}
Besides, we will consider a different situation when the link function starts to grow more slowly in certain areas compared with Assumption~\ref{assum:regret_bound_1}.
\begin{assumption}\label{assum1:regret_bound_2}
There exist some $C>1$ and $L,\kappa_C>0$, such that for any $x,y \in [-S,S]$, it satisfies that $\kappa_C|x-y|^C \leq |\mu(x)-\mu(y)| \leq L|x-y|$.
\end{assumption}
\begin{assumption} \label{assum2:regret_bound_2}
There exists some $\mathcal{L}>0$ satisfying $||X_t||_2 \geq \mathcal{L}$ for any $X_t \in \mathcal{X}_t$ and $t \geq1$.
\end{assumption}
Note that Assumption~\ref{assum1:regret_bound_2} is actually a weaker version of Assumption~\ref{assum:regret_bound_1} if we write $|x-y|=|x-y|^C\cdot|x-y|^{1-C} \geq \frac{1}{(2S)^{C-1}} |x-y|^C$. Therefore it is harder to control the difference lower bound between two function values. Moreover if $\mu$ is differentiable, Assumption~\ref{assum1:regret_bound_2} indicates that $\inf_{z \in [-S,S]} \mu'(z)=0$ is possible.
\begin{theorem}\label{thm:regret_bound_2}
Set $\sigma_t, \sigma_{\min}, \lambda, \delta, \tau_0$ as in Theorem~\ref{thm:regret_bound_1} and $\alpha = \frac{(C-1)\varepsilon}{C(1+\varepsilon)}$. Suppose $\nu_t \leq \nu$, then under Assumption~\ref{assumption_bd},~\ref{assumption_linkfunc},~\ref{assum1:regret_bound_2} and~\ref{assum2:regret_bound_2},  with probability at least $1-\frac{1}{T}$, we obtain 
\begin{align*}
\mathcal{R}(T)  
\leq \widetilde{\mathcal{O}} \left(\max\{\nu,2LS\}\frac{d^{\frac{3}{2}}L}{\kappa_C\mathcal{L}^{2(C-1)}}T^{1-\frac{\varepsilon}{C(1+\varepsilon)}} \right).
\end{align*}
\end{theorem}  
The regret order is $T^{1-\frac{\varepsilon}{[C(1+\varepsilon)]}}$. In the case of $C=1$, then Assumption~\ref{assum2:regret_bound_2} can be immediately removed and Theorem~\ref{thm:regret_bound_2} is reduced to Theorem~\ref{thm:regret_bound_1}.
\subsection{Proof Sketch}
At the end of this section, we will provide a quick proof sketch for Theorem~\ref{thm:confidence_region_bound},~\ref{thm:regret_bound_1} and~\ref{thm:regret_bound_2}.
\paragraph{Proof Sketch for Theorem~\ref{thm:confidence_region_bound}.}
The key step of bounding $\left\|\theta_{t}-\theta_{*}\right\|_{V_{t}}$ is to utilize a telescoping sum to break it into several cumulative errors. We manage to make sure that both the real context $\theta_*$ and the empirical estimate $\theta_t$ lie inside the central "quadratic" domain of the extended Huber loss $\ell(x)$. This operation is essential for immediate analyses with single step estimation error $X_t^T(\theta_*-\theta_t)$. In common cases when $\kappa$ is known, we directly have
\begin{align*}
  \frac{\kappa}{2}\lVert \theta_t-\theta_* \rVert_{\frac{X_tX_t^{T}} {\sigma_t^2}}^2 
  &\leq \frac{1}{\sigma_t^2}\int_{X_t^T\theta_t}^{X_t^T\theta_*}\mu(x)-\mu(X_t^T\theta_t)dx \\
  &\leq \langle \nabla\widetilde{\ell}_t(\theta_t),\theta_t-\theta_* \rangle,
\end{align*}
where $\widetilde{\ell}_t$ is the denoising huber loss~\cite{zheng2026nonlinearbandit}. Here we introduce a truncation parameter $\delta_t$ to discuss the value of $|X_t^T(\theta_*-\theta_t)|$ in two cases without involving $\kappa$.

When $|X_t^T(\theta_*-\theta_t)| \leq \delta_t$, directly we can give \begin{align*}
    0 \leq  \langle \nabla\widetilde{\ell}_t(\theta_t),\theta_t-\theta_* \rangle ,\quad \frac{1}{\alpha_t}\lVert \theta_t-\theta_* \rVert_{\frac{X_tX_t^{T}} {\sigma_t^2}}^2 \leq \frac{\delta_t^2}{\alpha_t}. 
\end{align*}
While $|X_t^T(\theta_*-\theta_t)| > \delta_t$ indicates
\begin{align*}
    \frac{|X_t^T(\theta_*-\theta_t)|}{2\sigma^2_t}\gamma_t \leq  \langle \nabla\widetilde{\ell}_t(\theta_t),\theta_t-\theta_* \rangle,
\end{align*}
here $\gamma_t>0$ is a positive parameter defined in Appendix~\ref{pf_general_upperbound}. The above discussion achieves a balance between estimation error and the gradient step, that is, a high error indicates more confident gradient control. Connecting $\widetilde{\ell}(x)$ with the original loss $\ell(x)$ permits us to separate denoising gradient step into several stochastic terms
\begin{align*}
    \langle \nabla\widetilde{\ell}_t(\theta_t),\theta_t-\theta_* \rangle=&\underbrace{2\langle \nabla\widetilde{\ell}_t(\theta_t)-\nabla{\ell}_t(\theta_t),\theta_t-\theta_* \rangle}_{\text{Term~A}} +
\underbrace{2\langle \nabla{\ell}_t(\theta_t),\theta_{t+1}-\theta_* \rangle}_{\text{Term~B}}+
\underbrace{2\langle \nabla{\ell}_t(\theta_t),\theta_t-\theta_{t+1} \rangle}_{\text{Term~C}}.
\end{align*}
The Bregman Proximal Inequality gives an upper bound on Term B, while the Cauchy-Schwartz Inequality and the AM-GM inequality immediately control Term C in the proof of Lemma~\ref{lemma_general_upperbound}.

Integrating above analyses we obtain a general bound
\begin{align*}
    \left\|\theta_{1}-\theta_{*}\right\|_{V_{1}}^2 \leq &\lambda S^2, \\
    \left\|\theta_{t+1}-\theta_{*}\right\|_{V_{t+1}} \leq &\lambda S^2+ \sum_{s=1}^{t}\left\|\nabla\ell_{s}(\theta_{s})\right\|_{V_{s+1}^{-1}}^2+ 
    \sum_{s=1}^{t}2\langle \nabla\widetilde{\ell}_s(\theta_s)-\nabla{\ell}_s(\theta_s),\theta_s-\theta_* \rangle+\sum_{s=1}^{t}\frac{\delta_s^2}{\alpha_s\sigma_s^2}+\\
&\sum_{s=1}^{t}\mathbf{1}_{\{|X_s^T(\theta_*-\theta_s)| > \delta_s\}}\frac{\frac{1}{\alpha_s}\lVert \theta_s-\theta_* \rVert_{X_sX_s^{T}}^2-\gamma_s\lVert \theta_s-\theta_* \rVert_{X_sX_s^{T}}}{\sigma_{s}^2}.
\end{align*}
In the appendix, We continue to bound first two sums separately with high probability. Approximately we have
\begin{align*}
    &\sum_{s=1}^{t}\left\|\nabla\ell_{s}(\theta_{s})\right\|_{V_{s+1}^{-1}}^2 = \max_{1\leq s \leq t}(\alpha_s)\widetilde{\mathcal{O}}(t^{\frac{1-\varepsilon}{1+\varepsilon}}),\\
    &\sum_{s=1}^{t}2\langle \nabla\widetilde{\ell}_s(\theta_s)-\nabla{\ell}_s(\theta_s),\theta_s-\theta_* \rangle =\max_{1\leq s \leq t}(\sqrt{\alpha_s}\beta_s)\widetilde{\mathcal{O}}(t^{n}),
\end{align*}
where $n=\frac{1-\varepsilon}{2(1+\varepsilon)}$. Meanwhile by setting
\begin{align*}
\delta_t=\frac{\min\{2S,\beta_t\left\|X_t\right\|_{V_{t}^{-1}} \} }{2\sqrt{k}},
\end{align*}
then we have
\begin{align*}
    \sum_{s=1}^{t}\frac{\delta_s^2}{\alpha_s\sigma_s^2} \leq \frac{1}{2} \max_{1\leq s \leq t}(\beta_s^2),
\end{align*}
and the last long term will finally vanish by further control on parameter $\alpha_t$.

In order to control $\left\|\theta_{t+1}-\theta_{*}\right\|_{V_{t+1}}$ by $\beta_{t+1}$, we only need
\begin{align*}
    \frac{1}{2}\beta_t^2 \approx \lambda S^2 + \max_{1\leq s \leq t}(\alpha_s)\widetilde{\mathcal{O}}(t^{2n}) + \max_{1\leq s \leq t}(\sqrt{\alpha_s}\beta_s)\widetilde{\mathcal{O}}(t^{n}).
\end{align*}
Solving the equation we eventually obtain
\begin{align*}
    \beta_t \approx \max_{1\leq s \leq t}(\sqrt{\alpha_s}) \widetilde{\mathcal{O}}(t^{n})=\max_{1\leq s \leq t}(\sqrt{\alpha_s}) \widetilde{\mathcal{O}}(t^{\frac{1-\varepsilon}{2(1+\varepsilon)}}),
\end{align*}
which conforms to detailed description in Theorem~\ref{thm:confidence_region_bound}.

\paragraph{Proof Sketch for Theorem~\ref{thm:regret_bound_1}.}
Recall the Lipschitz continuity of $\mu$, we can write a high probability bound of regret
\begin{align*}
    \mathcal{R}(T) &\leq \sum_{t=1}^{T} L \langle X_t^*-X_t, \theta_* \rangle \\
    &\leq L\sum_{t=1}^{T} \sup_{x \in \mathcal{X_t}, ||\theta-\theta_t||_{V_t} \leq \beta_t} \langle x, \theta \rangle -\langle X_t,\theta_* \rangle \\
    &\leq L\sum_{t=1}^{T} \langle X_t,\theta_t-\theta_* \rangle + \beta_t \left\|X_t\right\|_{V_{t}^{-1}} \\
    &\leq 2L\beta_t \sum_{t=1}^{T}\left\|X_t\right\|_{V_{t}^{-1}},
\end{align*}
due to Theorem~\ref{thm:confidence_region_bound} and the arm selection criterion. In this way, we should check the convergence of $\sum_{t=1}^{T}\left\|X_t\right\|_{V_{t}^{-1}}$ by discussing the value of $\sigma_t$.

 Denote $\mathcal{T}_1=\{t \in [T] |\sigma_t \in \{\nu_t,\sigma_{\min}\} \}$. When $t \in \mathcal{T}_1$, we have $\sigma_t =\mathcal{O}(1)$. Hence 
 \begin{align*}
      \sum_{t \in \mathcal{T}_1}\left\|X_t\right\|_{V_{t}^{-1}} &= \max_{1\leq t \leq T}(\sqrt{\alpha_t}) \sum_{t \in \mathcal{T}_1}  \sigma_tw_t\\
      &\leq \max_{1\leq t \leq T}(\sqrt{\alpha_t})\sum_{t=1}^{T}w_t^2 \cdot \mathcal{O} (\sqrt{T}) \\
      &\leq \max_{1\leq t \leq T}(\sqrt{\alpha_t}) \widetilde{\mathcal{O}} (\sqrt{T}), 
 \end{align*}
 with the help of the elliptical potential lemma. 
 
 When $t \notin \mathcal{T}_1$, we give 
 $\left\|X_t\right\|_{V_{t}^{-1}}/w_t^2 = \widetilde{\mathcal{O}}(1)$, which means $\sum_{t \notin \mathcal{T}_1}\left\|X_t\right\|_{V_{t}^{-1}}=  \widetilde{\mathcal{O}}(1)$. Combining the above conclusions with $\alpha_t = \widetilde{\mathcal{O}}(1)$ finishes the proof.
 
\paragraph{Proof Sketch for Theorem~\ref{thm:regret_bound_2}.}
When $\kappa$ vanishes, we only need to check the order of $\alpha_t$ according to Theorem~\ref{thm:confidence_region_bound}. The expression of $\alpha_t$ is given as
\begin{align*}
    \alpha_t=\max\left\{t^\alpha,\mathbf{1}_{\{X_t\neq \mathbf{0}\}}\frac{\min\{2S,\beta_t\|X_t\|_{V_{t}^{-1}}\}}{\gamma_t} \right\}.
\end{align*}
By using Assumption~\ref{assum1:regret_bound_2} and~\ref{assum2:regret_bound_2}, we utilize math induction and precise parameter control to prove that
\begin{align*}
    \alpha_t = \widetilde{\mathcal{O}}(t^{\alpha}),
\end{align*}
where $\alpha=(C-1)\varepsilon/[C(1+\varepsilon)]$. Consequently, by applying the same argument as in Appendix~\ref{pf_regret_bound_1}, we obtain a regret bound of $\widetilde{\mathcal{O}}(d^{\frac{3}{2}}T^{1-\frac{\varepsilon}{[C(1+\varepsilon)]}})$ with probability at least $1-1/T$.
\section{Experiments}\label{sec:experiments}
We evaluate DR-EHM in a simulation environment designed to represent the two regimes in our theory. The first uses a logistic link where $\kappa$ exists; the second applies a piecewise link to reflect its non-differentiability. Finally we test quadratic link whose derivative vanishes at the boundary. We examine the cumulative regret with its order, and the observed runtime. The experimental configurations below reproduce the settings reported in this section. 

\paragraph{Set up.}
We use a finite action set containing $K=15$ arms in dimension $d=2$. The unknown parameter is fixed as
\[
\theta_*=\frac{S}{\sqrt d}(1,1,..),
\]
which satisfies $\|\theta_*\|_2=S$. Rewards are corrupted by Student-$t$ noise with freedom degree $df=2.5$. We use the moment order $\varepsilon=0.99$ and corresponding bound $\nu=2$ to simulate a heavy-tailed scenario. The time horizon is set to $T=50{,}000$. Thus, the experiments evaluate DR-EHM in a heavy-tailed regime with a finite $(1+\epsilon)$-th moment. 

\begin{figure}[!h]
    \centering
    \begin{subfigure}[!h]{0.45\textwidth}
        \centering
        \includegraphics[width=\linewidth]{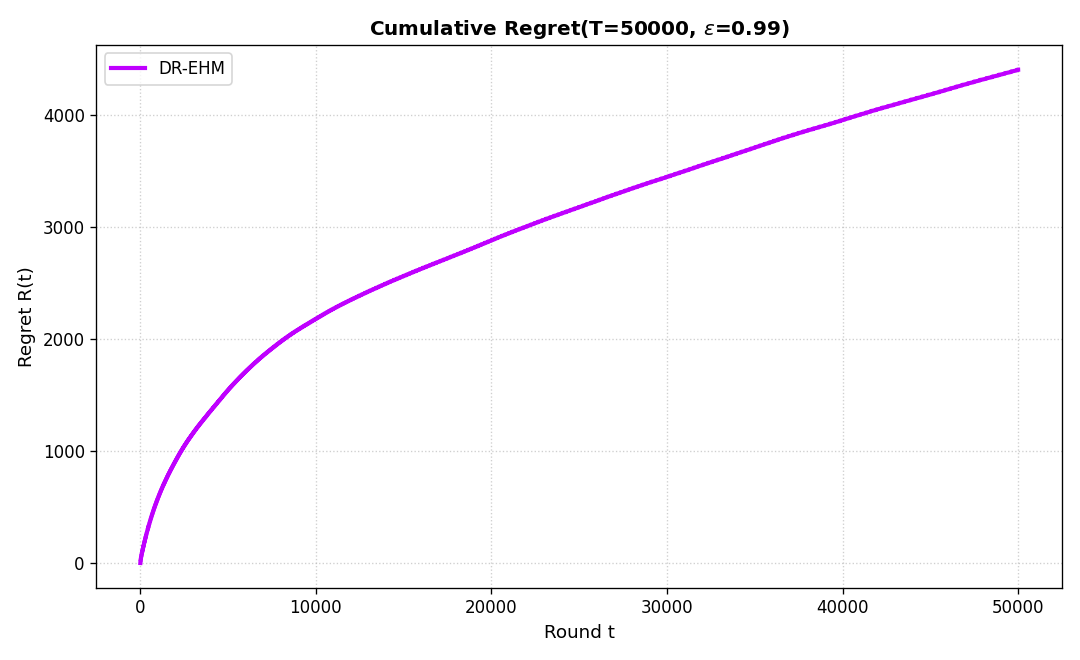}
        \caption{Cumulative Regret}
        \label{fig:regret-logistic}
    \end{subfigure}
    \hfill
    \begin{subfigure}[!h]{0.45\textwidth}
        \centering
        \includegraphics[width=\linewidth]{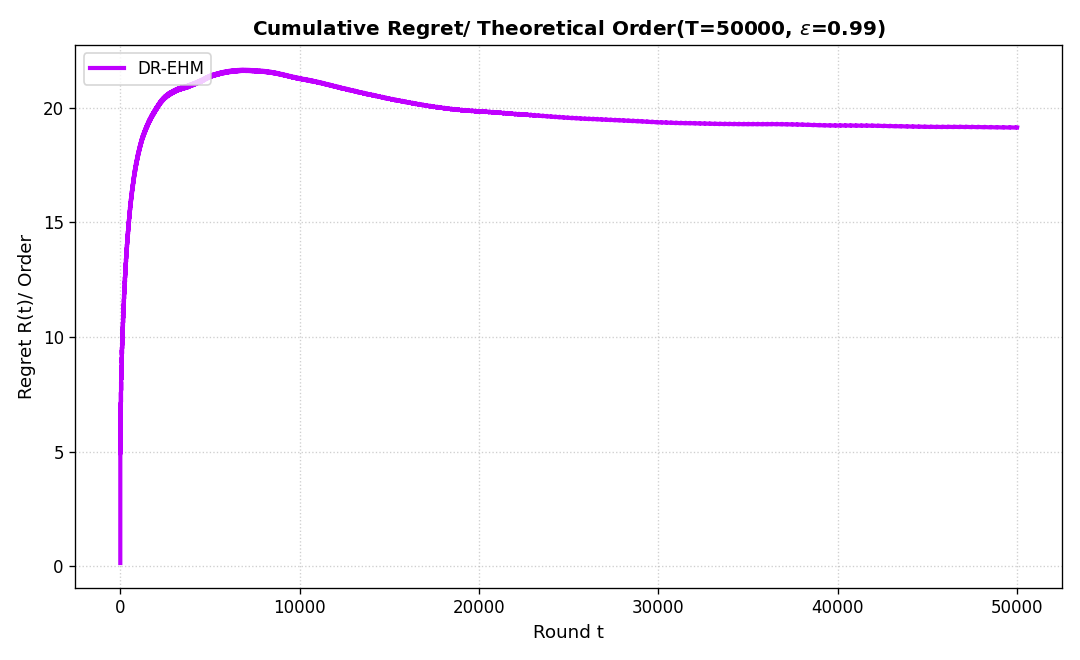}
        \caption{Normalized Regret}
        \label{fig:order-logistic}
    \end{subfigure}
    \caption{DR-EHM under logistic link}
    \label{fig:DR-EHM_performance_1}
\end{figure}

\paragraph{Logistic Link.}
We first consider the logistic link
\[
\mu(x)=\frac{10}{1+e^{-x}},\qquad x\in[-S,S],
\]
with $S=7$. Its derivative is
\[
\mu'(x)=\frac{10 e^{-x}}{(1+e^{-x})^2}.
\]
Consequently, a valid Lipschitz constant is $L=1/4$, and the minimum derivative is
\[
\kappa=\frac{10e^S}{(1+e^S)^2}
=\frac{10}{e^S+2+e^{-S}}
\approx 9.1\times10^{-3}.
\]
Note that the logistic link satisfies Assumption~\ref{assum:regret_bound_1} on $[-S,S]$. Thus this experiment evaluates the guarantee in Theorem~\ref{thm:regret_bound_1} with a time exponent of $1/(1+\varepsilon) \approx 1/2$. Numerical results are shown in Figure~\ref{fig:DR-EHM_performance_1}.

\begin{figure}[!h]
    \centering
    \begin{subfigure}[!h]{0.45\textwidth}
        \centering
        \includegraphics[width=\linewidth]{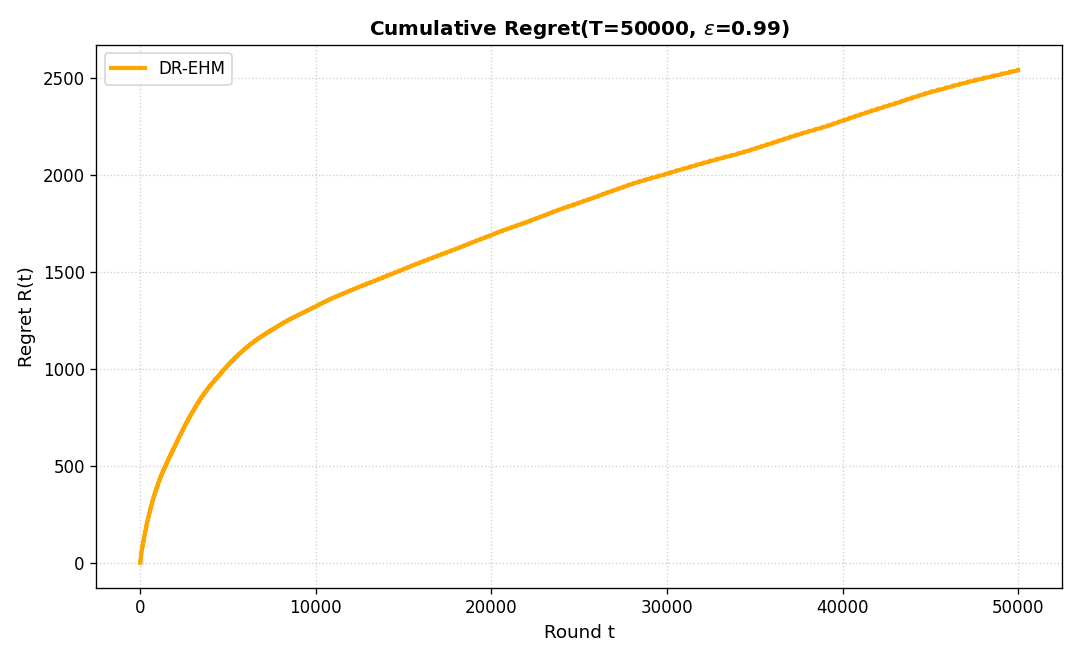}
        \caption{Cumulative Regret}
        \label{fig:regret-piecewise}
    \end{subfigure}
    \hfill
    \begin{subfigure}[!h]{0.45\textwidth}
        \centering
        \includegraphics[width=\linewidth]{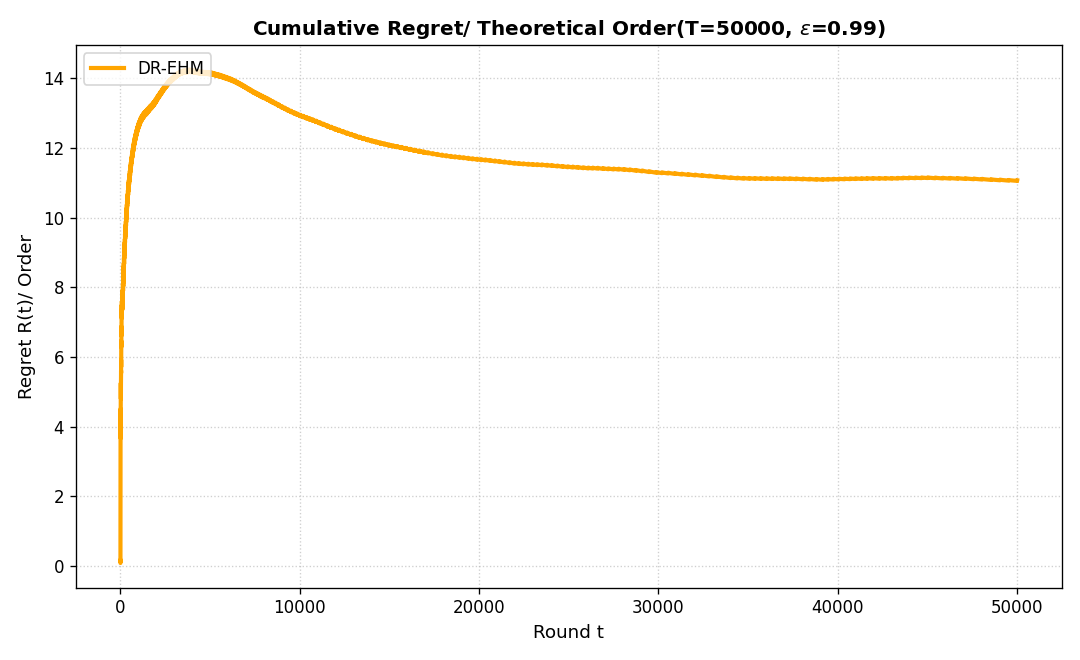}
        \caption{Normalized Regret}
        \label{fig:order-piecewise}
    \end{subfigure}
    \caption{DR-EHM under piecewise link}
    \label{fig:DR-EHM_performance_2}
\end{figure}

\paragraph{Piecewise Link.}
Then we look into a piecewise link 
\begin{align*}
    \mu(x)=\begin{cases} 
16/(2-x)^2 & \text{if } x \in [-S,0], \\
8/(1+e^{-x}) & \text{if } x \in (0,S].
\end{cases}
\end{align*}
with $S=8$. Apparently it is continuous but not differentiable at $0$ since $\mu'_{-}(0)= 4 \neq 2= \mu'_{+}(0)$.
It is also trivial to verify that the piecewise link meets Assumption~\ref{assum:regret_bound_1} on $[-S,S]$ with $L=4$ and $\kappa \approx 2.7 \times 10^{-3}$. This experiment which is displayed in Figure~\ref{fig:DR-EHM_performance_2}, verifies the claim in Theorem~\ref{thm:regret_bound_1} with the same time exponent as in logistic link.

\begin{figure}[!h]
    \centering
    \begin{subfigure}[!h]{0.45\textwidth}
        \centering
        \includegraphics[width=1\linewidth]{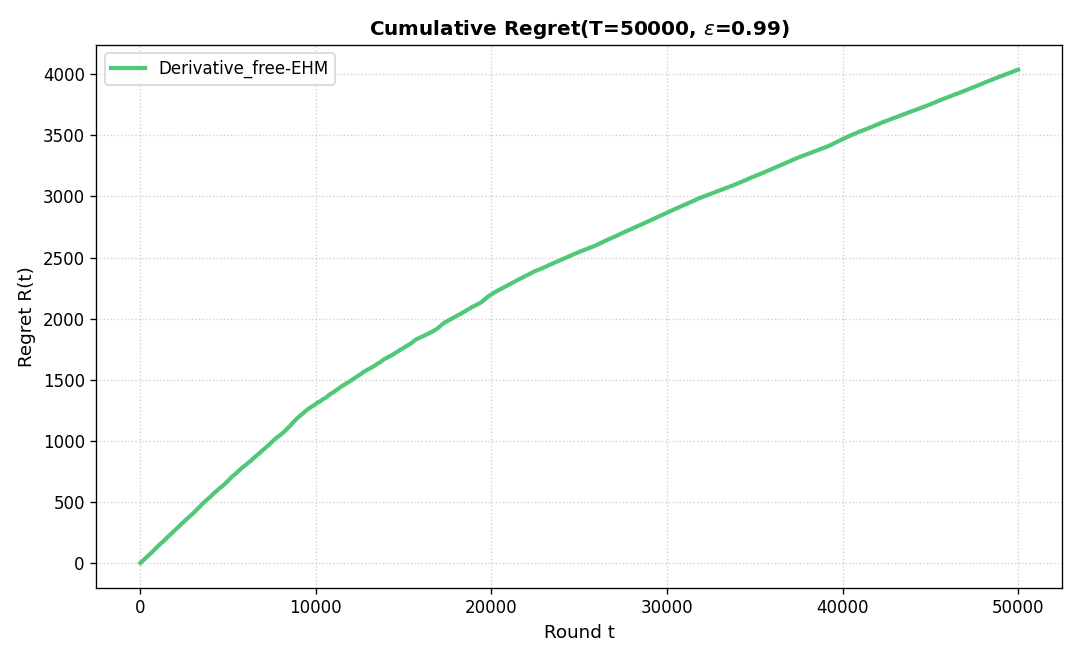}
        \caption{Cumulative Regret}
        \label{fig:regret-quadratic}
    \end{subfigure}
    \hfill
    \begin{subfigure}[!h]{0.45\textwidth}
        \centering
        \includegraphics[width=\linewidth]{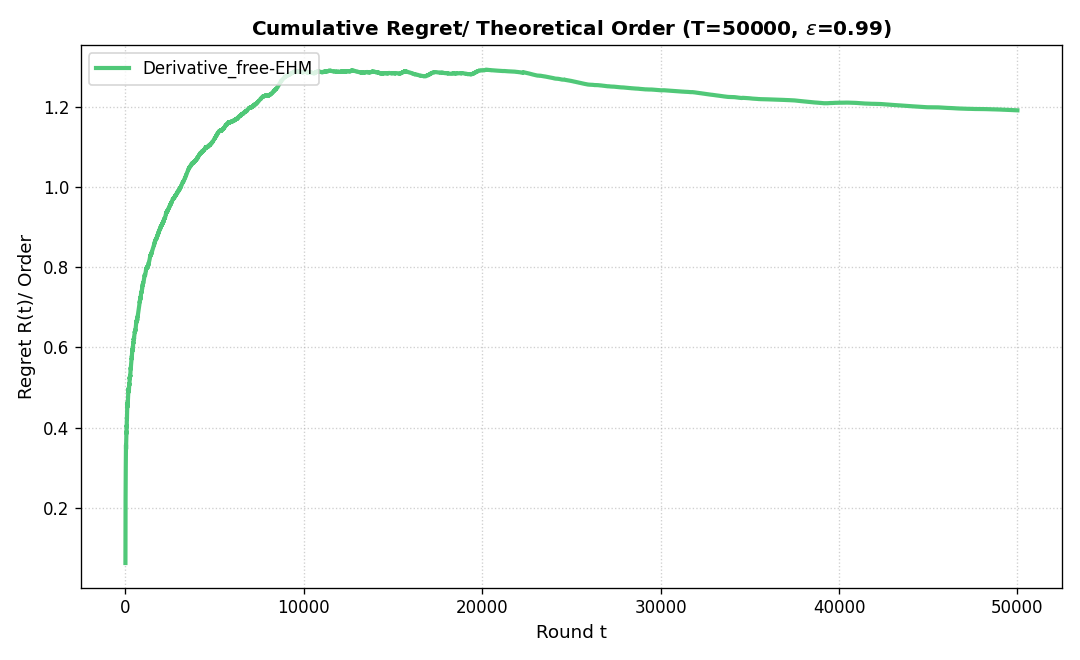}
        \caption{Normalized Regret}
        \label{fig:order-quadratic}
    \end{subfigure}
    \caption{DR-EHM under quadratic link}
    \label{fig:DR-EHM_performance_3}
\end{figure}

\paragraph{Quadratic Link.}
At last, we use the quadratic link
\[
\mu(x)=5(x+S)^2,\qquad x\in[-S,S],
\]
with $S=0.1$. Its derivative is $\mu'(x)=10(x+S)$, so that
\[
\sup_{x\in[-S,S]}\mu'(x)=2, \inf_{x\in[-S,S]}\mu'(x)=0.
\]
Apparently it does not satisfy Assumption~\ref{assum:regret_bound_1}. Nevertheless, for every $x,y\in[-S,S]$,
\[
|\mu(x)-\mu(y)|
=5|x-y||x+y+2S|
\geq5|x-y|^2.
\]
Hence the polynomial secant Assumption~\ref{assum1:regret_bound_2} holds with $C=2$, $\kappa_C=5$, and $L=2$.  The regret guarantee is given in Theorem~\ref{thm:regret_bound_2}, while corresponding experiment is shown in Figure~\ref{fig:DR-EHM_performance_3}. Direct computing gives a time exponent of $(2+\varepsilon)/[2(1+\varepsilon)] \approx 3/4$.

\paragraph{Regret Performance.}
The cumulative regret plot is intended to show the growth curve of the regret over the long run. The normalized regret plot provides a complementary view of the regret order by dividing the regret by the theoretical time order in Theorem~\ref{thm:regret_bound_1} and~\ref{thm:regret_bound_2}. The observed behaviors demonstrate that DR-EHM truly performs sublinear regret in the above two different cases and almost matches the order's upper bound when time horizon is relatively large.

\paragraph{Computational Cost.}
All experiments are conducted on a computer equipped with a 12th Gen Intel Core i5-1240P processor (12 cores and 16 threads) and 32 GB of RAM. The separate runtimes for three settings are $6.6$, $7.0$ and $8.3$ seconds on average. The one-pass structure ensures that the algorithm updates from the current observation while not replaying the full history. The quadratic case is more time-consuming, since parameter estimation of the same precision depends on extra iterations. The total time complexity is $\mathcal{O}(d^3)$, which grows only when the dimension $d$ increases, as more computations are needed to confirm the update directions. 

\section{Discussion}
Our study also highlights several theoretical challenges that remain open for future investigations. 
\begin{itemize}
    \item First, our algorithm currently requires strict monotonicity in link regularity to ensure stable exploration. Recently, this condition has been successfully removed in single index bandits (SIB) by~\cite{kang2026singleindex}, but they consider sub-gaussian noise and utilize special assumptions on the action distribution. Extending this to heavy-tailed GLB is highly challenging, as the unique identifiability of $\theta_*$ can easily break down in this situation. Developing new geometric or similar techniques like scoring function~\cite{kang2026singleindex} remains desirable.
    \item  Second, new progress in heavy-tailed MABs has managed to eliminate the need for knowledge of the $(1+\varepsilon)$-moment bound  under specific assumptions~\cite{genalti2026parameterfree}. Whether similar techniques can be integrated into GLB while maintaining low time complexity is still an open question.
    \item Last, we hope it is possible to leverage our algorithm to explore more complex scenarios. For instance, we can further consider the reward $r_t=\mu(X_t^T\theta_*)+\varepsilon_t+c_t,$
    where $c_t$ represents an unexpected adversarial corruption and the cumulative corruption level $C=\sum_{t=1}^T |c_t|$ is known~\cite{he2022nearly}. Besides, it is desirable to integrate DR-EHM into networks with side observations where a pulled action node reveals neighboring responses~\cite{kar2024sideobservations}. 
\end{itemize}

\section{Conclusion}
In this paper, we present DR-EHM, a novel derivative-relaxed variant of the extended Huber method designed for GLB under heavy-tailed noise. The fundamental motivation of our work comes from traditional regularity assumption, which offers extra knowledge of link's derivative. To remove this limitation, we assume the link function is not necessarily differentiable. The central design principle is to replace point-wise derivative information with finite-difference increments. We estimate link's changing rate $\approx \frac{\mu(x+h)-\mu(x)}{h}$, where $h$ refers to a carefully chosen step size. Under a uniform changing rate lower bound condition $\kappa > 0$ in GLB, the regret bound $\widetilde{\mathcal{O}}(d^{3/2}T^{1/(1+\varepsilon)})$ retains near optimality, i.e., with a time order of $1/(1+\varepsilon)$. Under a weaker condition, our analysis allows $\mu'$ to vanish even $\mu$ is differentiable and yields a sublinear regret of $\widetilde{\mathcal{O}}(d^{3/2}T^{1-\varepsilon/[C(1+\varepsilon)]})$ with $C>1$. The exponent $C$ captures the degree of the link's flatness. Furthermore, DR-EHM maintains high computational efficiency, requiring only minimal computation and memory per round. The robustness and efficiency of our algorithm has application value to real-life environments.

\bibliography{bib_arxiv}

%%%%%%%%%%%%%%%%%%%%%%%%%%%%%%%%%%%%%%%%%%%%%%%%%%%%%%%%%%%%%%%%%%%%%%%%%%%%%%%
%%%%%%%%%%%%%%%%%%%%%%%%%%%%%%%%%%%%%%%%%%%%%%%%%%%%%%%%%%%%%%%%%%%%%%%%%%%%%%%
% APPENDIX
%%%%%%%%%%%%%%%%%%%%%%%%%%%%%%%%%%%%%%%%%%%%%%%%%%%%%%%%%%%%%%%%%%%%%%%%%%%%%%%
%%%%%%%%%%%%%%%%%%%%%%%%%%%%%%%%%%%%%%%%%%%%%%%%%%%%%%%%%%%%%%%%%%%%%%%%%%%%%%%
\newpage
\appendix
\onecolumn

\section{Error Estimation Analysis} \label{error_analysis}
 We define event $A_{t} := \left\{\forall s=1,2,..,t,\ \left\|{\theta}_{s}-\theta_{*}\right\|_{V_{s}} \leq \beta_{s}\right\}$ for simplicity.

\begin{lemma}[general upperbound] \label{lemma_general_upperbound}
If  $\sigma_t \geq \sqrt{\frac{2[\mu(S)-\mu(-S)]\left\|X_t\right\|_{V_{t}^{-1}}}{\sqrt{\alpha_t}\tau_0t^{\frac{1-\varepsilon}{2(1+\varepsilon)}}}}$ and $A_t$ holds, then 
\begin{align*}
\left\|{\theta}_{t+1}-\theta_{*}\right\|_{V_{t+1}}^{2}
& \leq   \lambda S^2+ \sum_{s=1}^{t}\left\|\nabla\ell_{s}(\theta_{s})\right\|_{V_{s+1}^{-1}}^2 +\sum_{s=1}^{t}2\langle \nabla\widetilde{\ell}_s(\theta_s)-\nabla{\ell}_s(\theta_s),\theta_s-\theta_* \rangle+\\
&\sum_{s=1}^{t}\left(\frac{\delta_s^2}{\alpha_s\sigma_s^2}+ \mathbf{1}_{\{|X_s^T(\theta_*-\theta_s)| > \delta_s\}}\left( \frac{|X_s^T(\theta_*-\theta_s)|}{\alpha_s}-\gamma_s \right)\frac{|X_s^T(\theta_*-\theta_s)|}{\sigma_s^2}\right),
\end{align*}
where  $\gamma_t=\min_{\text{sgn}=\pm1}\left|\frac{\mu(X_t^T\theta_t +\text{sgn}\frac{\delta_t}{2})-\mu(X_t^T\theta_t)}{\mathbf{1}_{\{\text{sgn}\cdot X_t^T\theta_t \leq S-\frac{\delta_t}{2}\}}}\right|>0$.
\end{lemma}

\begin{proof}\label{pf_general_upperbound}
If $A_t$ holds, by the Cauchy-Schwartz inequality, it is easy to see that 
\begin{align} 
|\widetilde{z}_t(\theta_t)| 
&= \left|\frac{\mu(X_t^T\theta_*)-\mu(X_t^T\theta_t)}{\sigma_t}  \right| \\
&\leq \frac{\mu(S)-\mu(-S)}{\sigma_t}\\
&\leq \frac{[\mu(S)-\mu(-S)]\sigma_t}{\sigma_t^2}\\
&\leq \frac{\tau_0t^{\frac{1-\varepsilon}{2(1+\varepsilon)}}\sqrt{1+w_t^2}}{2w_t}=\frac{\tau_t}{2} \leq \tau_t.
\label{theta_t lies in quadratic area}
\end{align}
Meanwhile, $|\widetilde{z}_t(\theta_*)| =0 \leq \tau_t$. This tell us that line segment with endpoints $\theta_t$ and $\theta_*$ lies in the region where $|\widetilde{z}_t(\cdot)| \leq \tau_t$. 

Recalling the denoising Huber Loss $\widetilde{\ell}_t(\cdot)$ in Appendix A of \cite{zheng2026nonlinearbandit} and using Taylor expansion at $\theta_t$, we have
\begin{align*} 
\widetilde{\ell}_t(\theta_*)
&=\widetilde{\ell}_t(\theta_t)+\langle \nabla\widetilde{\ell}_t(\theta_t),\theta_*-\theta_t \rangle + \frac{1}{\sigma_t^2}\int_{X_t^T\theta_t}^{X_t^T\theta_*}\mu(x)-\mu(X_t^T\theta_t)dx\\
&\leq \widetilde{\ell}_t(\theta_t).
\end{align*}
In other words,
\begin{align}\label{general estimation}
  0\leq\frac{1}{\sigma_t^2}\int_{X_t^T\theta_t}^{X_t^T\theta_*}\mu(x)-\mu(X_t^T\theta_t)dx \leq \langle \nabla\widetilde{\ell}_t(\theta_t),\theta_t-\theta_* \rangle.  
\end{align}
Additionally, if $|X_t^T(\theta_*-\theta_t)| > \delta_t$ then
\begin{align*}
    \frac{1}{\sigma_t^2}\int_{X_t^T\theta_t}^{X_t^T\theta_*}\mu(x)-\mu(X_t^T\theta_t)dx 
    &\geq   \frac{1}{\sigma_t^2}\int_{\frac{1}{2}X_t^T(\theta_t+\theta_*)}^{X_t^T\theta_*}\mu(x)-\mu(X_t^T\theta_t)dx  \\
    &\geq \frac{|X_t^T(\theta_*-\theta_t)|}{2\sigma^2_t}\min_{\text{sgn}=\pm1}\left|\frac{\mu(X_t^T\theta_t +\text{sgn}\frac{\delta_t}{2})-\mu(X_t^T\theta_t)}{\mathbf{1}_{\{\text{sgn}\cdot X_t^T\theta_t \leq S-\frac{\delta_t}{2}\}}}\right|.
     \tag{$\mu$ is monotone increasing}
\end{align*}
Denoted by $\gamma_t=\min_{\text{sgn}=\pm1}\left|\frac{\mu(X_t^T\theta_t +\text{sgn}\frac{\delta_t}{2})-\mu(X_t^T\theta_t)}{\mathbf{1}_{\{\text{sgn}\cdot X_t^T\theta_t \leq S-\frac{\delta_t}{2}\}}}\right|$. As a result, combining with~\eqref{general estimation} gives
\begin{align*}
\mathbf{1}_{\{|X_t^T(\theta_*-\theta_t)| > \delta_t\}} \frac{|X_t^T(\theta_*-\theta_t)|}{2\sigma^2_t}\gamma_t
& \leq \frac{1}{\sigma_t^2}\int_{X_t^T\theta_t}^{X_t^T\theta_*}\mu(x)-\mu(X_t^T\theta_t)dx \\
& \leq \langle \nabla\widetilde{\ell}_t(\theta_t),\theta_t-\theta_* \rangle.
\end{align*}
Therefore we have
\begin{align} 
&\mathbf{1}_{\{|X_t^T(\theta_*-\theta_t)| > \delta_t\}} \frac{|X_t^T(\theta_*-\theta_t)|}{\sigma^2_t}\gamma_t 
\leq  2\langle \nabla\widetilde{\ell}_t(\theta_t),\theta_t-\theta_* \rangle\\
 & =\underbrace{2\langle \nabla\widetilde{\ell}_t(\theta_t)-\nabla{\ell}_t(\theta_t),\theta_t-\theta_* \rangle}_{\text{Term~A}} +
\underbrace{2\langle \nabla{\ell}_t(\theta_t),\theta_{t+1}-\theta_* \rangle}_{\text{Term~B}}+\underbrace{2\langle \nabla{\ell}_t(\theta_t),\theta_t-\theta_{t+1} \rangle}_{\text{Term~C}}.\label{denoising_estimation}
\end{align}

For Term B, by Bregman Proximal Inequality (Lemma 3.2 of \cite{chen1993convergence}), we have 
\begin{align} 
\text{Term~B} & \leq \left\|\theta_{t}-\theta_{*}\right\|_{V_{t+1}}^{2} - \left\|\theta_{t+1}-\theta_{*}\right\|_{V_{t+1}}^{2} - \left\|\theta_{t+1}-\theta_{t}\right\|_{V_{t+1}}^{2}\\
& = \left\|\theta_{t}-\theta_{*}\right\|_{V_{t}}^{2} + \frac{1}{\alpha_t}\lVert \theta_t-\theta_* \rVert_{\frac{X_tX_t^{T}}{\sigma_t^2}}^2
- \left\|\theta_{t+1}-\theta_{*}\right\|_{V_{t+1}}^{2} - \left\|\theta_{t+1}-\theta_{t}\right\|_{V_{t+1}}^{2}.\label{general bound for Tem B}
\end{align}

For Term C, by the Cauchy-Schwartz inequality and AM-GM inequality, we have
\begin{align} \label{general bound for Tem C}
\text{Term~C} \leq 2 \left\|\nabla\ell_{t}(\theta_{t})\right\|_{V_{t+1}^{-1}}\left\|\theta_{t+1}-\theta_{t}\right\|_{V_{t+1}} \leq \left\|\nabla\ell_{t}(\theta_{t})\right\|_{V_{t+1}^{-1}}^2 + \left\|\theta_{t+1}-\theta_{t}\right\|_{V_{t+1}}^2.
\end{align}

Combining \eqref{denoising_estimation}, \eqref{general bound for Tem B} and \eqref{general bound for Tem C}, and summing over $s=1$ to $t$, we obtain
\begin{align*}
\left\|\theta_{t+1}-\theta_{*}\right\|_{V_{t+1}}^{2} 
\leq&
\left\|\theta_{1}-\theta_{*}\right\|_{V_{1}}^{2}+ \sum_{s=1}^{t}\left\|\nabla\ell_{s}(\theta_{s})\right\|_{V_{s+1}^{-1}}^2 + \sum_{s=1}^{t}2\langle \nabla\widetilde{\ell}_s(\theta_s)-\nabla{\ell}_s(\theta_s),\theta_s-\theta_* \rangle+\\
&\sum_{s=1}^{t}\left(\frac{1}{\alpha_s}\lVert \theta_s-\theta_* \rVert_{\frac{X_sX_s^{T}}{\sigma_s^2}}^2-\mathbf{1}_{\{|X_s^T(\theta_*-\theta_s)| > \delta_s\}} \frac{|X_s^T(\theta_*-\theta_s)|}{\sigma^2_s}\gamma_s \right)\\
\leq& \lambda S^2+ \sum_{s=1}^{t}\left\|\nabla\ell_{s}(\theta_{s})\right\|_{V_{s+1}^{-1}}^2 +\sum_{s=1}^{t}2\langle \nabla\widetilde{\ell}_s(\theta_s)-\nabla{\ell}_s(\theta_s),\theta_s-\theta_* \rangle+\\
&\sum_{s=1}^{t}\left(\mathbf{1}_{\{|X_s^T(\theta_*-\theta_s)| \leq \delta_s\}}\frac{\delta_s^2}{\alpha_s\sigma_s^2}+\mathbf{1}_{\{|X_s^T(\theta_*-\theta_s)| > \delta_s\}} \left( \frac{|X_s^T(\theta_*-\theta_s)|}{\alpha_s}-\gamma_s \right)\frac{|X_s^T(\theta_*-\theta_s)|}{\sigma_s^2}\right)\\
\leq& \lambda S^2+ \sum_{s=1}^{t}\left\|\nabla\ell_{s}(\theta_{s})\right\|_{V_{s+1}^{-1}}^2 +\sum_{s=1}^{t}2\langle \nabla\widetilde{\ell}_s(\theta_s)-\nabla{\ell}_s(\theta_s),\theta_s-\theta_* \rangle+\\
&\sum_{s=1}^{t}\left(\frac{\delta_s^2}{\alpha_s\sigma_s^2}+ \mathbf{1}_{\{|X_s^T(\theta_*-\theta_s)| > \delta_s\}}\left( \frac{|X_s^T(\theta_*-\theta_s)|}{\alpha_s}-\gamma_s \right)\frac{|X_s^T(\theta_*-\theta_s)|}{\sigma_s^2}\right).
\end{align*}
This completes the proof.
\end{proof}

\begin{lemma} [gradient loss control] \label{lemma_gradient_loss_control}
If $\sigma_t \geq \max\{\nu_t,\sigma_{\min},\frac{1}{\sqrt{\alpha_t}}\left\|X_t\right\|_{V_{t}^{-1}},\sqrt{\frac{2[\mu(S)-\mu(-S)]\left\|X_t\right\|_{V_{t}^{-1}}}{\sqrt{\alpha_t}\tau_0t^{\frac{1-\varepsilon}{2(1+\varepsilon)}}}}\}$ while $\alpha_t \geq \alpha$,  for any $t \geq 1$ and with probability at least $1-\delta$,  we have
\begin{align*}
\sum_{s=1}^{t}\left\|\nabla\ell_{s}(\theta_{s})\right\|^{2}_{V_{s+1}^{-1}} 
\leq \max_{1 \leq s \leq t}(4\alpha_s)  
\left(3\tau_0^2t^{\frac{1-\varepsilon}{1+\varepsilon}}\log \frac{2T^2}{\delta}+\frac{ [\mu(S)-\mu(-S)]^2}{\sigma_{\min}^2}k\right).
\end{align*}
\end{lemma}

\begin{proof}
Follow detailed proof of Lemma 3 in \cite{zheng2026nonlinearbandit}, we have
\begin{align*}
\left\|\nabla\ell_{t}(\theta_{t})\right\|_{V_{t+1}^{-1}}^{2}
\leq &\underbrace{2\min\left\{\left|\frac{\varepsilon_t}{\sigma_t}\right|,\tau_t\right\}^2\left\|\frac{X_t}{\sigma_t}\right\|_{V_{t+1}^{-1}}^{2}}_{TermC.1}+\\
&\underbrace{2\min\left\{\left|\frac{\mu(\langle X_t,\theta_*\rangle)-\mu(\langle X_t,\theta_t\rangle)}{\sigma_t}\right|,\tau_t\right\}^2\left\|\frac{X_t}{\sigma_t}\right\|_{V_{t+1}^{-1}}^{2}}_{TermC.2},
\end{align*}
for any $t \geq 1$ and with probability at least $1-\delta$. Note that
\begin{align}
\sum_{s=1}^{t}2\min\left\{\left|\frac{\varepsilon_s}{\sigma_s}\right|,\tau_s\right\}^2\left\|\frac{X_s}{\sigma_s}\right\|_{V_{s+1}^{-1}}^{2}
&\leq \max_{1 \leq s \leq t}\left(\alpha_s\right) \cdot
12t^{\frac{1-\varepsilon}{1+\varepsilon}}\tau_0^2\log \frac{2T^2}{\delta}, \label{Term C.1 analysis}
\end{align}
where we set $\tau_0 \geq \frac{\sqrt{2k}(\log 3T)^{\frac{1-\varepsilon}{2(1+\varepsilon)}}}{(\log \frac{2T^2}{\delta})^{\frac{1}{1+\varepsilon}}}.$

For Term C.2, a simple computation shows
\begin{align*}
2\min\left\{\left|\frac{\mu(\langle X_t,\theta_*\rangle)-\mu(\langle X_t,\theta_t\rangle)}{\sigma_t}\right|,\tau_t\right\}^2\left\|\frac{X_t}{\sigma_t}\right\|_{V_{t+1}^{-1}}^{2} 
\leq \frac{2\alpha_t [\mu(S)-\mu(-S)]^2}{\sigma_{\min}^2} \frac{w_t^2}{1+w_t^2},
\end{align*}
where $w_t=\left\|\frac{1}{\sqrt{\alpha_t}}\frac{X_t}{\sigma_t}\right\|_{V_{t}^{-1}} $. Therefore,
\begin{align}
&\sum_{s=1}^{t}2\min\left\{\left|\frac{\mu(\langle X_s,\theta_*\rangle)-\mu(\langle X_s,\theta_s\rangle)}{\sigma_s}\right|,\tau_s\right\}^2\left\|\frac{X_s}{\sigma_s}\right\|_{V_{s+1}^{-1}}^{2}  \\ 
&\leq \max_{1 \leq s \leq t}(2\alpha_s)\left|\frac{\mu(\langle X_s,\theta_*\rangle)-\mu(\langle X_s,\theta_s\rangle)}{\sigma_s}\right|^2\sum_{s=1}^{t}w_s^2 \\
&\leq \max_{1 \leq s \leq t}(4\alpha_s)\frac{ [\mu(S)-\mu(-S)]^2}{\sigma_{\min}^2}k. \label{Term C.2 Analysis}
\end{align}

Combining \eqref{Term C.1 analysis} and \eqref{Term C.2 Analysis} completes the proof.
\end{proof}

\begin{lemma}[distance control] \label{lemma_distance_control}
If 
\begin{align*}
\sigma_t\geq\max\left\{\nu_t,\sigma_{\min},\frac{1}{\sqrt{\alpha_t}}\left\|X_t\right\|_{V_{t}^{-1}},\sqrt{\frac{2[\mu(S)-\mu(-S)]\left\|X_t\right\|_{V_{t}^{-1}}}{\sqrt{\alpha_t}\tau_0t^{\frac{1-\varepsilon}{2(1+\varepsilon)}}}}\right\},
\end{align*}
 while $\alpha_t \geq \alpha$, then for any $t \geq 1$ and with probability at least $1-2\delta$,  we have
\begin{align*}
&\sum_{s=1}^{t}2\langle \nabla\widetilde{\ell}_s(\theta_s)-\nabla{\ell}_s(\theta_s),\theta_s-\theta_* \rangle \mathds{1}_{A_s} \leq  \max_{1 \leq s \leq t}\left(19\sqrt{2}\sqrt{\alpha_s} \beta_s \right)  \tau_0 t^{\frac{1-\varepsilon}{2(1+\varepsilon)}} \log(\frac{2T^2}{\delta}).
\end{align*}
\end{lemma}

\begin{proof}
See detailed proof of Lemma 4 in \cite{zheng2026nonlinearbandit}.
\end{proof}

\section{Proof of Theorem ~\ref{thm:confidence_region_bound}}\label{pf_ucb}

\begin{proof}
Based on Lemma ~\ref{lemma_general_upperbound},~\ref{lemma_gradient_loss_control} and ~\ref{lemma_distance_control}, if $A_t$ holds for all $t \geq 1$,
set 
\begin{align*}
\sigma_t=\max\left\{\nu_t,\sigma_{\min},\frac{1}{\sqrt{\alpha_t}}\left\|X_t\right\|_{V_{t}^{-1}},\sqrt{\frac{2[\mu(S)-\mu(-S)]\left\|X_t\right\|_{V_{t}^{-1}}}{\sqrt{\alpha_t}\tau_0t^{\frac{1-\varepsilon}{2(1+\varepsilon)}}}}\right\}.
\end{align*}

Then, for any $t \geq 1$ and with probability at least $1-3\delta$, we have
\begin{align*}
&\lambda S^2+ \sum_{s=1}^{t}\left\|\nabla\ell_{s}(\theta_{s})\right\|_{V_{s+1}^{-1}}^2 +\sum_{s=1}^{t}2\langle \nabla\widetilde{\ell}_s(\theta_s)-\nabla{\ell}_s(\theta_s),\theta_s-\theta_* \rangle \mathds{1}_{A_s}+\\
&\sum_{s=1}^{t}\left(\frac{\delta_s^2}{\alpha_s \sigma_s^2}+ \mathbf{1}_{\{|X_s^T(\theta_*-\theta_s)| > \delta_s\}}\left( \frac{|X_s^T(\theta_*-\theta_s)|}{\alpha_s}-\gamma_s \right)\frac{|\widetilde{z}_{s}(\theta_s)|}{\sigma_s}\right)\\
&\leq \lambda S^2+\max_{1 \leq s \leq t}(4\alpha_s)  
\left(3\tau_0^2t^{\frac{1-\varepsilon}{1+\varepsilon}}\log \frac{2T^2}{\delta}+\frac{ [\mu(S)-\mu(-S)]^2}{\sigma_{\min}^2}k\right)+
 \max_{1 \leq s \leq t}\left(19\sqrt{2}\sqrt{\alpha_s} \beta_s \right)  \tau_0 t^{\frac{1-\varepsilon}{2(1+\varepsilon)}} \log(\frac{2T^2}{\delta})+\\
 & \sum_{s=1}^{t}\left(\frac{\delta_s^2}{\alpha_s\sigma_s^2}+ \mathbf{1}_{\{|X_s^T(\theta_*-\theta_s)| > \delta_s\}}\left( \frac{|X_s^T(\theta_*-\theta_s)|}{\alpha_s}-\gamma_s \right)\frac{|X_s^T(\theta_*-\theta_s)|}{\sigma_s^2}\right).
\end{align*}
Remember we set
\begin{align*}
&\delta_t=\frac{\min\{2S,\beta_t\left\|X_t\right\|_{V_{t}^{-1}} \} }{2\sqrt{k}}, \quad \gamma_t=\min_{\text{sgn}=\pm1}\left|\frac{\mu(X_t^T\theta_t +\text{sgn}\frac{\delta_t}{2})-\mu(X_t^T\theta_t)}{\mathbf{1}_{\{\text{sgn}\cdot X_t^T\theta_t \leq S-\frac{\delta_t}{2}\}}}\right|,\\
&\alpha_t=\max\left\{t^\alpha,\mathbf{1}_{\{X_t\neq \mathbf{0}\}}\frac{\min\{2S,\beta_t\|X_t\|_{V_{t}^{-1}}\}}{\gamma_t} \right\} \geq \alpha_0 =1,\\ 
&\sigma_{\min}= \mu(S)-\mu(-S), \quad k=d\log \left(1+\frac{T}{\alpha_0\lambda\sigma_{\min}^2d} \right), \quad \tau_0=\frac{\sqrt{2k}(\log3T)^{\frac{1-\varepsilon}{2(1+\varepsilon)}}}{(\log\frac{2T^2}{\delta})^{\frac{1}{1+\varepsilon}}}.
\end{align*}
Therefore, by substituting the values to  parameters above, for any $t \geq 1$ and with probability at least  $1-3\delta$, that
\begin{align*}
&\lambda S^2+ \sum_{s=1}^{t}\left\|\nabla\ell_{s}(\theta_{s})\right\|_{V_{s+1}^{-1}}^2 +\sum_{s=1}^{t}2\langle \nabla\widetilde{\ell}_s(\theta_s)-\nabla{\ell}_s(\theta_s),\theta_s-\theta_* \rangle\mathds{1}_{A_s}+\\
&\sum_{s=1}^{t}\left(\frac{\delta_s^2}{\alpha_s\sigma_s^2}+\mathbf{1}_{\{|X_s^T(\theta_*-\theta_s)| > \delta_s\}} \left( \frac{|X_s^T(\theta_*-\theta_s)|}{\alpha_s}-\gamma_s \right)\frac{|X_{s}^{T}(\theta_*-\theta_s)|}{\sigma_s^2}\right)\\
&\leq  \lambda S^2 +\max_{1 \leq s \leq t}(4\alpha_s)  
\left(3\tau_0^2t^{\frac{1-\varepsilon}{1+\varepsilon}}\log \frac{2T^2}{\delta}+k\right)+\\
&\max_{1 \leq s \leq t}(19\sqrt{2}\sqrt{\alpha_s}) \max_{1 \leq s \leq t} \left( \beta_s\right)\tau_0t^{\frac{1-\varepsilon}{2(1+\varepsilon)}}\log \frac{2T^2}{\delta}+\frac{1}{2}\max_{1 \leq s \leq t} \left( \beta_s^2\right).
\end{align*}

Then for all $t \geq$1, by choosing
\begin{align*}
    \beta_{t+1}=\max_{1 \leq s \leq t}(\sqrt{\alpha_s})\left(38\sqrt{2}\tau_0t^{\frac{1-\varepsilon}{2(1+\varepsilon)}}\left( \sqrt{\log \frac{2T^2}{\delta}}+\frac{1}{19}\right)^2+ 2\sqrt{2k} \right)+\sqrt{2\lambda} S ,
\end{align*}
assuming that $A_t$ holds for all $t \geq 1$,  with probability at least $1-3\delta$, that
\begin{align}
\beta_{t+1}^2 & \geq \lambda S^2+ \sum_{s=1}^{t}\left\|\nabla\ell_{s}(\theta_{s})\right\|_{V_{s+1}^{-1}}^2 +\sum_{s=1}^{t}2\langle \nabla\widetilde{\ell}_s(\theta_s)-\nabla{\ell}_s(\theta_s),\theta_s-\theta_* \rangle\mathbf{1}_{A_s}+\\
&\sum_{s=1}^{t}\left(\frac{\delta_s^2}{\alpha_s\sigma_s^2}+\mathbf{1}_{\{|X_s^T(\theta_*-\theta_s)| > \delta_s\}} \left( \frac{|X_s^T(\theta_*-\theta_s)|}{\alpha_s}-\gamma_s \right)\frac{|X_s^T(\theta_*-\theta_s)|}{\sigma_s^2}\right).\label{beta_t_bound}
\end{align}

For simplicity, let $\mathcal{B}$ denote $\{\forall t \geq 1,\eqref{beta_t_bound} ~\text{is true} \}$, we obtain that $\mathbb{P}(\mathcal{B})\geq 1-3\delta$. In the following contents, we will use induction to verify $B \subset \mathcal{A}:=\cap_{t \geq 1}A_t$ (hence $\mathbb{P}(\mathcal{A}) \geq \mathbb{P}(B)\geq1-3\delta$). 

Suppose $\mathcal{B}$ is true. For the case $t=1$, $\left\|{\theta}_{1}-\theta_{*}\right\|_{V_{1}}\leq \sqrt{\lambda}S =\beta_1$. When $A_s$ is true for $\forall s \in [t](t \geq1)$, we continue to prove that $A_{t+1}$ also holds. In fact,
\begin{align*}
&\left\|{\theta}_{t+1}-\theta_{*}\right\|_{V_{t+1}}\\
&\leq  \lambda S^2+ \sum_{s=1}^{t}\left\|\nabla\ell_{s}(\theta_{s})\right\|_{V_{s+1}^{-1}}^2 +\sum_{s=1}^{t}2\langle \nabla\widetilde{\ell}_s(\theta_s)-\nabla{\ell}_s(\theta_s),\theta_s-\theta_* \rangle \mathbf{1}_{A_s} +\\
&\sum_{s=1}^{t}\left(\frac{\delta_s^2}{\alpha_{s}\sigma_{s}^2}+ \mathbf{1}_{\{|X_s^T(\theta_*-\theta_s)| > \delta_s\}}\left( \frac{|X_s^T(\theta_*-\theta_s)|}{\alpha_s}-\gamma_s \right)\frac{|X_s^T(\theta_*-\theta_s)|}{\sigma_s^2}\right) \tag{Lemma~\ref{lemma_general_upperbound}}\\
& \leq \beta_{t+1}. \tag{because of \eqref{beta_t_bound}}
\end{align*}
Thus we can conclude that $A_t$ is true for all $t \geq 1$ and $\mathbb{P}(\mathcal{A}) \geq \mathbb{P}(B)\geq1-3\delta$.\\
Therefore for any $\delta \in (0,1)$, with probability at least $1-3\delta$, for any $t \geq 1$, we have
\begin{align*}
\left\|{\theta}_{t+1}-\theta_{*}\right\|_{V_{t+1}} \leq \max_{1 \leq s \leq t}(\sqrt{\alpha_s})\left(38\sqrt{2}\tau_0t^{\frac{1-\varepsilon}{2(1+\varepsilon)}}\left( \sqrt{\log \frac{2T^2}{\delta}}+\frac{1}{19}\right)^2+ 2\sqrt{2k} \right)+\sqrt{2\lambda} S .
\end{align*}
This completes the proof.
\end{proof}

\section{Proof of Theorem~\ref{thm:regret_bound_1}}\label{pf_regret_bound_1}  

\begin{proof}
We first bound the following two expressions by the Cauchy-Schwartz inequality. With probability at least $1-3\delta$, we claim that
\begin{align}\label{arm_bound}
\begin{cases}
\langle X_t^*,\theta_*\rangle \leq \langle X_t^*,\theta_t \rangle+\beta_{t}\left\|X_t^*\right\|_{V_{t}^{-1}}  \leq \langle X_t,\theta_t \rangle+\beta_{t}\left\|X_t\right\|_{V_{t}^{-1}}\quad \text{for any $t \geq 1$},\\
\langle X_t,\theta_*\rangle \geq \langle X_t,\theta_t \rangle-\beta_{t}\left\|X_t\right\|_{V_{t}^{-1}} \quad \text{for any $t \geq 1$}.
\end{cases}
\end{align}
Hence with probability at least $1-3\delta$,
\begin{align}
\langle X_t^*,\theta_*\rangle-\langle X_t,\theta_*\rangle
& \leq 
\langle X_t^*,\theta_t \rangle-\langle X_t,\theta_t \rangle+\beta_{t}\left\|X_t^*\right\|_{V_{t}^{-1}}+\beta_{t}\left\|X_t\right\|_{V_{t}^{-1}}  \\
& \leq2 \beta_{t}\left\|X_t\right\|_{V_{t}^{-1}}.  \label{regret_analysis_1}
\end{align}
The last inequality holds due to arm selection criterion provided in Algorithm~\ref{alg:DR-EHM}. 

With probability at least $1-3\delta$ that
\begin{align*}
    \mathcal{R}(T)
    &=\sum_{t=1}^{T} [\mu(\langle X_t^*, \theta_*\rangle)-\mu(\langle X_t, \theta_*\rangle)]\\
    &\leq \sum_{t=1}^{T}2 \beta_{t}L\left\|X_t\right\|_{V_{t}^{-1}}.
\end{align*}
Next, we discuss the situation separately according to the value of $\sigma_t$.\\
$\textbf{1}^{\circ} \quad  \text{Case} \quad \mathcal{T}_1=\{t \in [T] |\sigma_t \in \{\nu_t,\sigma_{\min}\} \}$:
With the help of Assumption~\ref{assum:regret_bound_1}, we have
\begin{align*}
    \frac{\min\{ 2S,\beta_t\left\|X_t\right\|_{V_{t}^{-1}} \}}{\gamma_t} 
     \leq \frac{4\sqrt{k}}{\kappa}  = \widetilde{\mathcal{O}}( \frac{\sqrt{d}}{\kappa}).
\end{align*}
As a result,
\begin{align*}
    \max_{1 \leq t \leq T}(\alpha_t) \leq \widetilde{\mathcal{O}}( \frac{\sqrt{d}}{\kappa}).
\end{align*}

By setting $\sigma_{\min}=\mu(S)-\mu(-S)$, we have
\begin{align}\label{case_1}
\sum_{t \in \mathcal{T}_1}2 \beta_{t}L\left\|X_t\right\|_{V_{t}^{-1}}
&\leq 2 \beta_{T}L\max_{1\leq t \leq T}(\sqrt{\alpha_t})\sum_{t \in \mathcal{T}_1}\left\|\frac{1}{\sqrt{\alpha_s}}X_t\right\|_{V_{t}^{-1}}\\
    &= 2 \beta_{T}L\max_{1\leq t \leq T}(\sqrt{\alpha_t})
\sum_{t \in \mathcal{T}_1}  \sigma_tw_t \\
&\leq 2 \beta_{T}L\max_{1\leq t \leq T}(\sqrt{\alpha_t})\sqrt{\sum_{t=1}^{T} \max\{\nu_t,\mu(S)-\mu(-S)\}^2}\sqrt{\sum_{t=1}^{T}w_t^2} \\
& \leq 2 \beta_{T} \sqrt{T} L\max_{1\leq t \leq T}(\sqrt{\alpha_t})\sqrt{2k} \max\{\nu,2LS\}\\
&= \widetilde{\mathcal{O}}\left( \max\{ \nu,2LS \} \frac{d^{\frac{3}{2}}L}{\kappa}T^{\frac{1}{1+\varepsilon}}\right).
\end{align}

by the Cauchy-Schwartz inequality and the elliptical potential lemma (Lemma 7, \cite{wang2025heavy}).\\
$\textbf{2}^{\circ} \quad  \text{Case} \quad \mathcal{T}_2=\left\{t \in T |\sigma_t \in \left\{ \frac{1}{\sqrt{\alpha_t}}\left\|X_t\right\|_{V_{t}^{-1}},\sqrt{\frac{2[\mu(S)-\mu(-S)]\left\|X_t\right\|_{V_{t}^{-1}}}{\sqrt{\alpha_t}\tau_0t^{\frac{1-\varepsilon}{2(1+\varepsilon)}}}}\right\} \right\}:$

Note that 
\begin{align*}
\frac{\alpha_t\sigma_t^2}{\left\|X_t\right\|_{V_{t}^{-1}}} \leq \max \{\frac{1}{\sqrt{\lambda}},\frac{2[\mu(S)-\mu(-S)]\sqrt{\alpha_t}}{\tau_0t^{\frac{1-\varepsilon}{2(1+\varepsilon)}}}\}\leq  {\widetilde{\mathcal{O}}}(\frac{LS}{d^{\frac{1}{4}}\sqrt{\kappa}}).
\end{align*}

Therefore, we have the estimation
\begin{align} \label{case_2}
\sum_{t \in \mathcal{T}_2}2 \beta_{t}L\left\|X_t\right\|_{V_{t}^{-1}}
\leq 2 \beta_{T+1}L\sum_{t \in \mathcal{T}_2} \frac{\alpha_t\sigma_t^2}{\left\|X_t\right\|_{V_{t}^{-1}}}w_t^2 &\leq  \widetilde{{\mathcal{O}}}(T^{\frac{1-\varepsilon}{2(1+\varepsilon)}}).
\end{align}

If we set $\lambda=d^{\frac{3}{2}}$ and combine the above bounds, we obtain
\begin{align*}
\mathcal{R}(T) \leq \widetilde{\mathcal{O}}\left( \max\{ \nu,2LS \} \frac{d^{\frac{3}{2}}L}{\kappa}T^{\frac{1}{1+\varepsilon}}\right).
\end{align*}
This completes the proof. 
\end{proof}

\section{Proof of Theorem~\ref{thm:regret_bound_2}} \label{pf_regret_bound_2}
\begin{proof}
According to Appendix~\ref{pf_ucb} and~\ref{pf_regret_bound_1}, we only need to recheck the order of $\max_{1\leq s \leq t}(\alpha_s)$ and follow identical steps to give the regret bound. Note that 
\begin{align}
    \beta_{t+1}\left\|X_{t+1}\right\|_{V_{t+1}^{-1}} &\geq \widetilde{\mathcal{O}}(\sqrt{d\max_{1\leq s \leq t}(\alpha_s)}t^{\frac{1-\varepsilon}{2(1+\varepsilon)}})\frac{\left\| X_{t+1}\right\|_2^2}{\left\|X_{t+1}\right\|_{V_{t+1}}} \\
    &\geq \widetilde{\mathcal{O}}(\frac{\sqrt{d\max_{1\leq s \leq t}(\alpha_s)}\mathcal{L}^2t^{\frac{1-\varepsilon}{2(1+\varepsilon)}}}{t^{\frac{1-\alpha}{2}}}).\label{lower_bound}
\end{align}
The first inequality holds due to Cauchy-Schwartz inequality while the second utilizes Assumption \ref{assumption_bd} and \ref{assum2:regret_bound_2}. We will again use math induction to show that $\max_{1\leq s \leq t}(\alpha_s) \leq \widetilde{\mathcal{O}}(t^\alpha)$ for all $t$. When $t=1$, $\alpha_1=\max\{1,\mathbf{1}_{\{X_1\neq \mathbf{0}\}}\frac{\min\{2S,\beta_1\|X_1\|_{V_{1}^{-1}}\}}{\gamma_1}\}\leq \widetilde{\mathcal{O}}(1)$. Suppose $\max_{1\leq s \leq \tau}(\alpha_s) \leq \widetilde{\mathcal{O}}(\tau^\alpha)$ stands for all $\tau \leq t$. If $\max_{1\leq s \leq {t+1}}(\alpha_s) \leq \max_{1\leq s \leq t}(\alpha_s)$,  then due to previous assumption, $\alpha_{t+1} \leq \widetilde{\mathcal{O}}\left((t+1)^\alpha \right) $ automatically holds. We only need to consider $\max_{1\leq s \leq {t+1}}(\alpha_s)> \max_{1\leq s \leq t}(\alpha_s)$. Equivalently $\alpha_{t+1}=\max_{1\leq s \leq {t+1}}(\alpha_s)> \max_{1\leq s \leq t}(\alpha_s)$. We go on to discuss the value of $\alpha_{t+1}$.\\
If $\alpha_{t+1}=(t+1)^\alpha$, directly we have $\alpha_{t+1} \leq \widetilde{\mathcal{O}}\left((t+1)^\alpha \right) $.\\
Else if $\alpha_{t+1} =\frac{\min\{2S,\beta_{t+1}\|X_{t+1}\|_{V_{t+1}^{-1}}\}}{\gamma_{t+1}}$, then
\begin{align}
    \alpha_{t+1}&=\frac{\min\{2S,\beta_{t+1}\|X_{t+1}\|_{V_{t+1}^{-1}}\}}{\gamma_{t+1}}\\
    &\leq  \frac{(4\sqrt{k})^C}{\kappa_C \cdot \min\{ 2S,\beta_{t+1}\left\|X_{t+1}\right\|_{V_{t+1}^{-1}} \}^{C-1}} \tag{Assumption~\ref{assum1:regret_bound_2}}\\
    &\leq \widetilde{\mathcal{O}}\left(\frac{\sqrt{d}t^{(C-1)(\frac{\varepsilon}{1+\varepsilon}-\frac{\alpha}{2})}}{\kappa_C\mathcal{L}^{2(C-1)}\max_{1\leq s \leq t}(\alpha_s)^{\frac{C-1}{2}}}\right) \tag{because of \eqref{lower_bound}}\\
    &\leq \widetilde{\mathcal{O}}\left(\frac{\sqrt{d}(t+1)^{\alpha}}{\kappa_C\mathcal{L}^{2(C-1)}}\right).\tag{$ \max_{1\leq s \leq t}(\alpha_s) \geq t^\alpha$ and$\quad \alpha=\frac{(C-1)\varepsilon}{C(1+\varepsilon)} $}
\end{align}
Hence $\max_{1\leq s \leq t+1}(\alpha_s) \leq \widetilde{\mathcal{O}}((t+1)^\alpha)$ still holds.
Consequently we can obtain the regret bound by similar discussion in Appendix~\ref{pf_regret_bound_1}: with probability $\geq 1- 1/T$,
\begin{align*}
    \mathcal{R}(T) &\leq \widetilde{\mathcal{O}} \left(\max\{\nu,2LS\}\frac{d^{\frac{3}{2}}L}{\kappa_C\mathcal{L}^{2(C-1)}}T^{\frac{1}{1+\varepsilon}+\alpha} \right)\\
    &=\widetilde{\mathcal{O}} \left(\max\{\nu,2LS\}\frac{d^{\frac{3}{2}}L}{\kappa_C\mathcal{L}^{2(C-1)}}T^{1-\frac{\varepsilon}{[C(1+\varepsilon)]}} \right).
\end{align*}
The proof is now completed.
\end{proof}
%%%%%%%%%%%%%%%%%%%%%%%%%%%%%%%%%%%%%%%%%%%%%%%%%%%%%%%%%%%%%%%%%%%%%%%%%%%%%%%
%%%%%%%%%%%%%%%%%%%%%%%%%%%%%%%%%%%%%%%%%%%%%%%%%%%%%%%%%%%%%%%%%%%%%%%%%%%%%%%

\end{document}